\documentclass{article}
\PassOptionsToPackage{table}{xcolor}
\usepackage[T1]{fontenc}
\usepackage{iclr2027_conference,times}

\newif\ifpreprint
\preprinttrue
\ifpreprint\iclrfinalcopy\fi

\usepackage{amsmath,amsfonts,bm}

\def\1{\bm{1}}

\def\va{{\bm{a}}}

\def\ve{{\bm{e}}}

\def\vg{{\bm{g}}}
\def\vh{{\bm{h}}}

\def\vI{{\bm{I}}}

\def\vo{{\bm{o}}}
\def\vp{{\bm{p}}}
\def\vq{{\bm{q}}}

\def\vz{{\bm{z}}}

\def\mJ{{\bm{J}}}

\def\mS{{\bm{S}}}

\DeclareMathAlphabet{\mathsfit}{\encodingdefault}{\sfdefault}{m}{sl}
\SetMathAlphabet{\mathsfit}{bold}{\encodingdefault}{\sfdefault}{bx}{n}

\newcommand{\R}{\mathbb{R}}

\usepackage{booktabs}
\usepackage{hyperref}
\usepackage{xcolor}

\newif\ifshowrevisions
\showrevisionstrue
\ifpreprint\showrevisionsfalse\fi
\newcommand{\revisioncolor}{\ifshowrevisions\color{blue}\fi}
\DeclareRobustCommand{\rev}[1]{{\revisioncolor#1}}
\newenvironment{revision}{\revisioncolor}{}
\usepackage{url}
\usepackage{graphicx}
\usepackage{caption}
\usepackage[capitalise]{cleveref}
\usepackage{multirow}
\usepackage{wrapfig}
\usepackage{placeins}
\usepackage{tikz}
\usepackage{algorithm,algpseudocode,float}
\newcommand{\pendingfigure}[2]{%
  \IfFileExists{#1}{\includegraphics[width=0.98\linewidth]{#1}}{%
    \fbox{\parbox[c][32mm][c]{0.92\linewidth}{\centering\textbf{Draft figure slot}\\[1ex]#2}}}}
\newcommand{\myttt}[1]{{\fontfamily{lmtt}\selectfont #1}}

\title{Steering Policies with Emergent Registers}

\author{
\parbox{0.95\linewidth}{
Bahri Batuhan Bilecen$^{1,3}$,
Korrawe Karunratanakul$^{1}$,
Vasileios Choutas$^{2}$,
\\
Thabo Beeler$^{2}$,
Bernt Schiele$^{3}$,
Jan Eric Lenssen$^{3,4}$,
Siyu Tang$^{1}$
\\[0.5em]
\normalfont
$^{1}$ETH Zürich \quad
$^{2}$Google \quad
$^{3}$Max Planck Institute for Informatics \quad
$^{4}$Saarland University
}
}

\begin{document}

\maketitle
\ifpreprint\lhead{Preprint}\fi

\begin{abstract}
Vision-language-action (VLA) policies acquire rich manipulation skills, yet deployment may require using these skills in ways not seen during training, such as manipulating new objects, correcting an ongoing reach, or avoiding a designated region. Test-time steering can provide guidance to the policy for these issues without retraining. Prior steering methods largely modify the action-generation process, such as its latent noise or flow dynamics. We instead ask whether steering can act through visual representations within the VLM backbone. Across multiple VLAs, we find that action tokens concentrate attention on visually uninformative image patches, resembling registers in Vision Transformers. We call these \emph{action registers}. Surprisingly, masking attention to action registers changes predicted trajectories far more than masking attention to task-relevant image tokens. We therefore introduce \myttt{RegiSteer}, which applies test-time residuals to action registers to steer frozen VLAs toward desired Cartesian directions while leaving detailed manipulation to the policy. \myttt{RegiSteer} improves manipulation across generalist and specialist policies without weight updates, remains robust to noisy spatial guidance, and supports spatial safety constraints. \myttt{https://three-bee.github.io/registeer\_website}
\end{abstract}

{
\begin{center}
\includegraphics[width=0.99\linewidth]{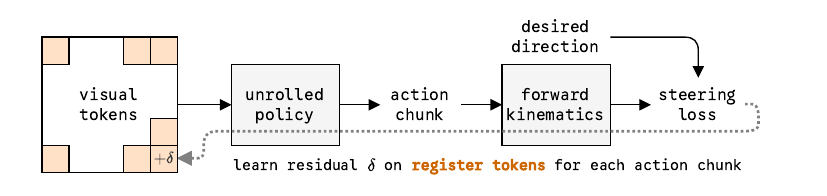}
\captionsetup{type=figure}
\caption{\textbf{\myttt{RegiSteer} steers a frozen VLA by applying a test-time residual $\delta$ to identified action registers.} A single backward pass computes a residual that locally increases end-effector progress along a desired 3D direction, while keeping all policy weights frozen.}
\label{fig:teaser0}
\end{center}
}

\section{Introduction}
\label{sec:introduction}

Vision-language-action (VLA) models trained on diverse robot datasets acquire manipulation skills that transfer beyond their training tasks, yet deployment conditions often differ from those seen during training. Out-of-domain objects and scenes may appear~\citep{atreya2025roboarena}, while shifts in lighting, appearance, or camera viewpoint can degrade performance~\citep{pumacay2024colosseum}. New obstacles or safety constraints may also arise only at deployment. Adapting to each such condition through retraining requires costly additional data and computation~\citep{song2026omniguide}. Instead, \emph{inference-time steering} adapts a frozen policy using guidance available at deployment~\citep{du2025dynaguide,tang2026frs}: external inputs from operators can correct ongoing motion~\citep{chan2026tokensteering,kao2026flow}, while geometric guidance can redirect the robot or steer it away from unsafe regions~\citep{song2026omniguide}.

Aforementioned steering methods largely intervene on the action-generation process, such as flow dynamics, latent noise, or reference actions. We instead ask whether a VLA can be steered from its visual representation side, before action generation. We study attention from \emph{action tokens}, which generate robot actions, to \emph{image tokens} within the VLM backbone. Across several VLA architectures, we observe action tokens place unusually high attention on a small set of visually uninformative image patches, such as padding borders or static backgrounds (\cref{fig:reg_visual}). Resembling the register phenomenon in Vision Transformers~\citep{darcet2024registers}, we call these image tokens \emph{action registers}. Further investigation shows that action registers are shared across tasks, within each VLA type, appearing at fixed locations (\cref{fig:register_locations}). Surprisingly, masking attention to action registers changes predicted trajectories substantially more than masking attention to task-relevant image tokens (\cref{fig:motion_perturbed}), suggesting uninformative visual tokens provide a compact steering interface.

Therefore, we propose \myttt{RegiSteer}, which repurposes these {fixed-location action-registers} as control handles by optimizing a small residual $\delta$ on them while keeping the VLA frozen. Given a desired Cartesian direction, we unroll action generation, map the predicted action chunk to end-effector motion through forward kinematics, and optimize $\delta$ to align the resulting motion with the desired direction (\cref{fig:teaser0}). The guidance specifies \emph{where} the robot should move, while the pretrained VLA determines \emph{how} to execute the manipulation and grasping from visual observations.

\begin{figure}
\centering
\includegraphics[width=1.0\linewidth]{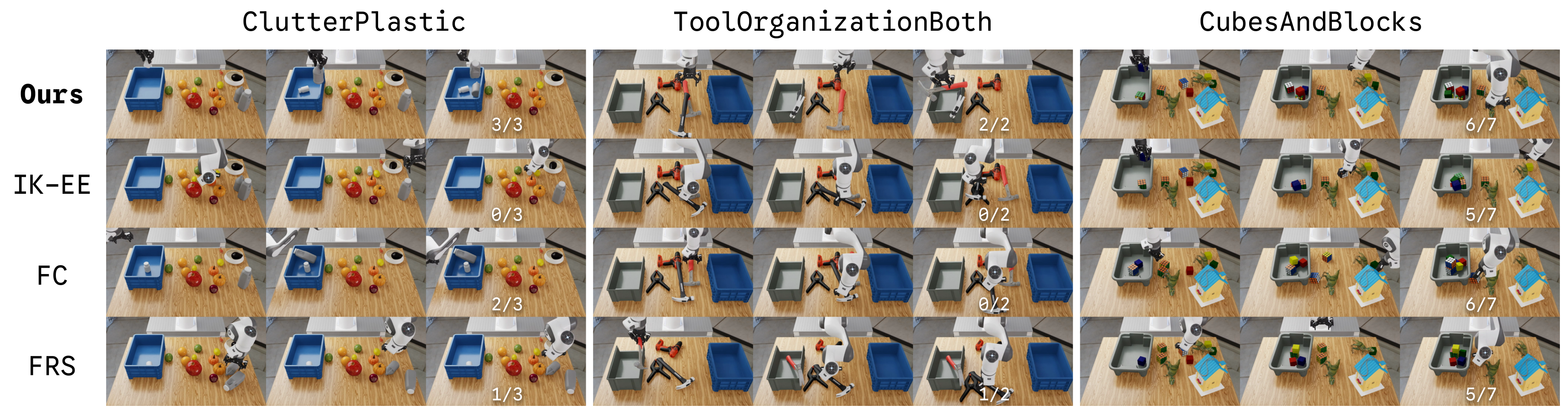}
\caption{\textbf{Register steering places more objects in challenging scenarios.} Qualitative comparison of steering methods on $\pi_{0.5}$~\citep{physicalintelligence2025pi05} on the RoboLab~\cite{yang2026robolab} benchmark. Rows show \myttt{RegiSteer} (ours), inverse-kinematics on end-effector (IK-EE), Flow Control~\citep{kao2026flow}, and FRS~\citep{tang2026frs}; columns show three frames per episode. Tasks from left to right: \emph{Put all plastic bottles away in the bin} (3 bottles), \emph{Put hammers in the right bin} (2 hammers), and \emph{Put all the cubes and blocks in the bin} (7 objects). All methods perform competitively on the basic pick-and-place task (right), where objects share similar geometry and grasp affordances. \myttt{RegiSteer} places more objects in the more diverse examples.}
\label{fig:teaser_visual}
\end{figure}

Across $\pi_0$~\citep{black2025pi0}, $\pi_{0.5}$~\citep{physicalintelligence2025pi05}, and GR00T N1.6~\citep{nvidia2025grootn16}, \myttt{RegiSteer} improves manipulation on 120-task RoboLab benchmark~\citep{yang2026robolab} (\cref{fig:robolab_summarized,fig:teaser_visual}). On relational tasks, $\pi_{0.5}$ object placement rises from $15.8\%$ to $21.7\%$ and task success from $3.4\%$ to $6.5\%$, relative gains of $37\%$ and $91\%$. For $\pi_0$, relational-task success reaches $13.0\%$, compared with $4.9\%$ for the strongest baseline in this category. On complex tasks, GR00T N1.6 object placement increases from $7.2\%$ to $32.0\%$, versus $19.4\%$ with IK-EE (\cref{tab:robolab_detailed}). For OpenVLA~\citep{kim2025openvla}, success on LIBERO-PRO~\citep{liu2023libero,zhou2025liberopro} swapped object locations rises from $0\%$ to $65\%$ (\cref{tab:openvla_libero_eval}). After steering with \myttt{RegiSteer}, policy retains visual feedback under noisy waypoint guidance (\cref{tab:noise_robustness,fig:waypoint_noise}). Importantly, steering with \myttt{RegiSteer} also enables spatial safety constraints, such as avoiding designated regions (\cref{fig:repel}).

\section{Related Work}
\label{sec:related_work}

\paragraph{Registers and attention artifacts.}
Vision Transformers can develop high-norm tokens at fixed, low-information image locations that persist across inputs, receive disproportionate attention, and appear to serve as internal computational storage. \citet{darcet2024registers} termed these artifacts \emph{registers} and showed that adding dedicated register tokens during training removes them from spatial patch tokens. \citet{jiang2025registers} further localized this phenomenon to a sparse set of neurons and redirected their activations into untrained register tokens at test time. Similar high-magnitude, semantically weak activations have been observed in language models~\citep{sun2024massive}\rev{, which also form attention sinks, tokens that draw attention from all queries~\citep{xiao2024efficient}}. We observe a related phenomenon in VLAs: the same visually uninformative token locations consistently receive high action attention across tasks and environments. Unlike traditional ViT registers, however, these tokens do not exhibit unusually large value-vector norms; they are attention outliers rather than magnitude outliers. \rev{Unlike attention sinks, they are selected mainly by action queries (\cref{tab:register_sinks})}. We show that these \emph{action registers} strongly influence predicted trajectories and can serve as control handles for action generation.

\paragraph{Inference-time steering of robot policies.}
Recent work steers frozen diffusion and flow policies by modifying their action-generation process. DynaGuide uses gradients from an external dynamics model~\citep{du2025dynaguide}, while DSRL optimizes the policy's latent noise space with reinforcement learning~\citep{wagenmaker2025steering}. Flow Reversal Steering (FRS) maps coarse reference actions to nearby actions supported by the policy prior~\citep{tang2026frs}, and Flow Control (FC) modifies the initial condition of the flow process using control inputs~\citep{kao2026flow}. VLS synthesizes differentiable rewards with a VLM to guide diffusion or flow sampling~\citep{liu2026vls}. Relatedly, SkillMimicGen composes learned skills with motion-planned transit motions, providing coarse geometric guidance between skills~\citep{garrett2024skillmimicgen}. Token Steering intervenes directly in discrete action-token space for autoregressive VLAs~\citep{chan2026tokensteering}. Residual Semantic Steering (RSS) combines instruction expansion with a decoding rule that separates language guidance from visual affordances~\citep{zhan2026rss}, while FOREWARN uses a world model and a latent-aligned VLM to evaluate candidate action plans~\citep{wu2025forewarn}. \rev{Steerable Policies~\citep{chen2026steerable} require retraining VLAs on steering commands}. \myttt{RegiSteer} instead optimizes a directional objective through visual tokens, retaining frozen weights and the original decoder.

\paragraph{Internal representations in VLAs.}
A complementary line of work studies what control-relevant information is encoded inside pretrained models. Activation steering can manipulate internal representations of multimodal models to control their behavior~\citep{sivakumar2025steervlm}. In VLAs, \citet{haon2025mechanistic} identify semantic directions such as motion direction and speed and show that intervening on them causally changes robot behavior. Other work identifies task-relevant attention heads for efficient adaptation~\citep{mitra2025mechanistic}, navigation heads that detect trajectory deviations~\citep{jeong2026navigationheads}, and action-conditioned attention that reveals task-relevant visual tokens~\citep{luo2026look}. More general conditioning methods steer frozen transformers through learned input tokens or residual representations~\citep{sohn2023visual,das2023learning}. We identify existing action registers through attention and causal masking, then optimize residuals on these tokens.

\section{Preliminaries}
\label{sec:preliminaries}

\textbf{Actions in VLA policies.}
A VLA uses a vision-language model (VLM) to map images and language instructions $\ell$ to robot actions. At rollout timestep $t$, the observation $\vo_t$ contains images $\vI_t$ and proprioception $\vq_t$. We separately denote the visual encoder $E$ from the multimodal backbone $\phi$:
\begin{equation}
    \vh_t
    =
    \phi(E(\vI_t),\ell;\vq_t).
    \label{eq:vlm-backbone}
\end{equation}
The representation $\vh_t$ is mapped to actions either autoregressively through discrete action tokens~\citep{kim2025openvla}, or through a continuous diffusion/flow action head~\citep{chi2023diffusion,physicalintelligence2025pi05}. In the latter, the action head $\psi$ reuses $\vh_t$ across $N$ denoising or flow steps,
\begin{equation}
    \vz_{n-1}
    =
    \psi
    (\vh_t,\vq_t,\vz_n,n),
    \qquad n=1,\ldots,N.
    \label{eq:action-head-denoising}
\end{equation}
Here $\vz_n\in\R^{H\times k}$ is the intermediate action chunk, refined from noise $\vz_N$ to actions $\va_{t:t+H-1}=\vz_0$. The chunk contains $H$ actions of dimension $k$, executed by the robot's low-level PID controller.

\paragraph{Forward and inverse kinematics.}
Let $\vq\in\R^{n_q}$ denote the arm joint configuration, excluding gripper actuation and other non-arm action dimensions. Forward kinematics (FK) maps $\vq$ to the Cartesian position of the end effector (EE),
\begin{equation}
    \vp_{\mathrm{EE}} = f_{\mathrm{EE}}(\vq) \in \R^3.
    \label{eq:ee-fk}
\end{equation}
For a desired EE position $\vp_{\mathrm{EE}}^\star$, the desired Cartesian displacement is
$\Delta\vp_{\mathrm{EE}}=\vp_{\mathrm{EE}}^\star-f_{\mathrm{EE}}(\vq)$.
Locally, FK can be linearized as
\begin{equation}
    \Delta\vp_{\mathrm{EE}}
    \approx
    \mJ_{\mathrm{EE}}(\vq)\Delta\vq,
    \qquad
    \mJ_{\mathrm{EE}}(\vq)
    =
    \frac{\partial f_{\mathrm{EE}}}{\partial\vq}(\vq)
    \in\R^{3\times n_q}.
    \label{eq:ee-jacobian}
\end{equation}
Using the pseudoinverse of the Jacobian gives the approximate joint displacement
$\Delta\vq=\mJ_{\mathrm{EE}}^\dagger(\vq)\Delta\vp_{\mathrm{EE}}$.
At timestep $t$, we therefore define the local IK-EE joint target as
\begin{equation}
    \vq_t^{\mathrm{IK}}
    =
    \vq_t
    +
    \Delta\vq
    .
    \label{eq:ee-ik-action}
\end{equation}

IK-EE is convenient for waypoint steering because it requires only a 3D EE target rather than targets for the full arm. Cartesian-target pipelines are commonly combined with predefined grasps, IK, and collision-free motion planning~\citep{fontanals2014integrated,zimmermann2020multilevel}. We therefore take IK-EE as a baseline for free-space steering and compare it with \myttt{RegiSteer}, which retains the VLA's learned whole-arm behavior and is robust to noisy waypoints (\cref{tab:noise_robustness,fig:waypoint_noise}).
\section{Methodology}
\label{sec:methodology}

\subsection{Identifying action registers and steering}
\label{sec:identifying_registers}
We explain how we identify image tokens that receive concentrated attention from action queries (i.e. our action registers), test their influence by masking, and use them for steering.

\begin{figure}[ht!]
\centering
\begin{minipage}[t]{0.57\textwidth}
\centering
\includegraphics[width=\linewidth]{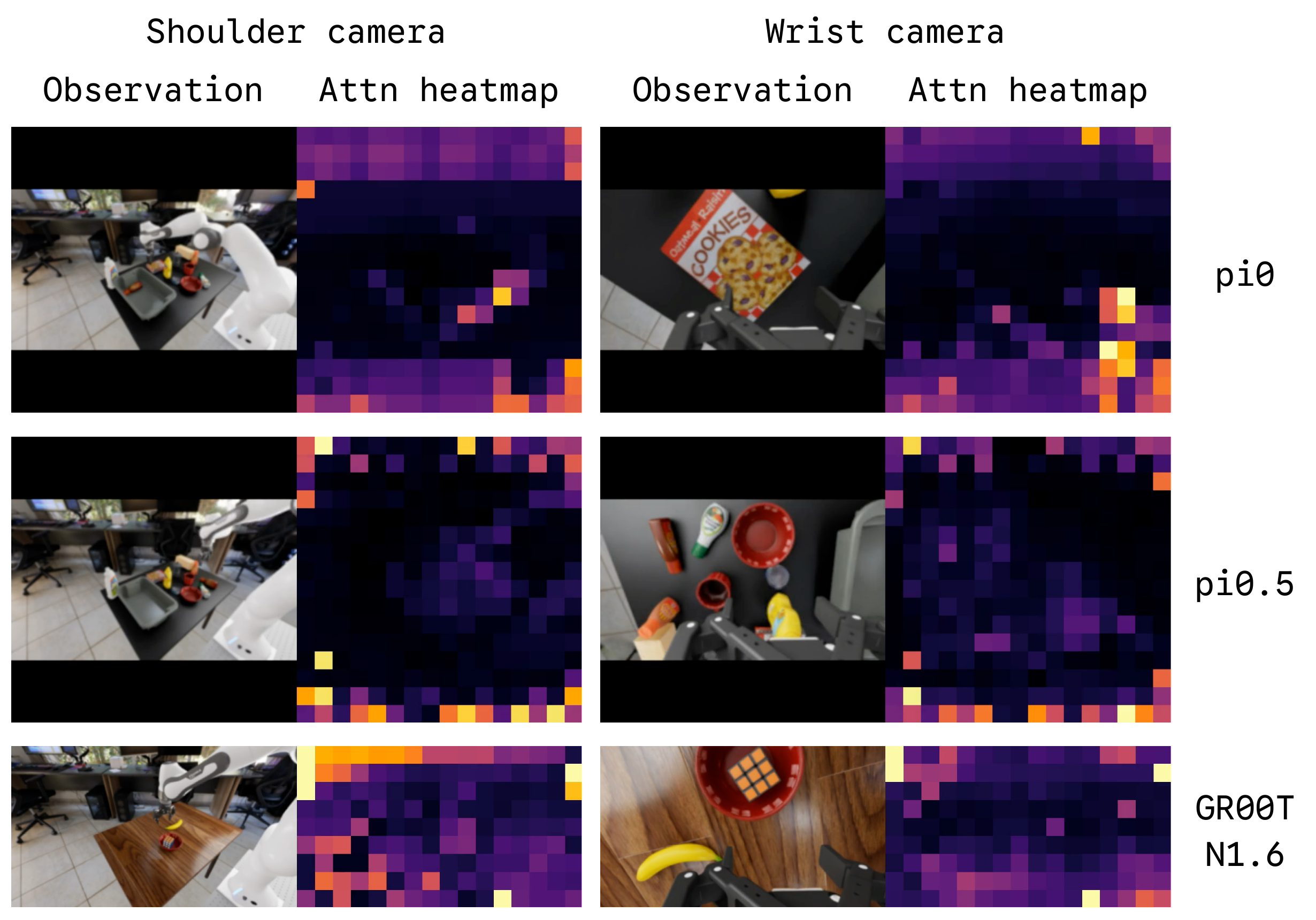}
\caption{\textbf{Action attention concentrates on visually uninformative image regions.} Shoulder and wrist views for $\pi_0$, $\pi_{0.5}$, and GR00T N1.6 show cross-attention $A_p$ from action queries to image patches. Peaks fall on padding borders in $\pi_0$ and $\pi_{0.5}$, and static regions in GR00T N1.6, rather than objects of interest.}
\label{fig:reg_visual}
\end{minipage}
\hspace{0.01\textwidth}%
\begin{minipage}[t]{0.41\textwidth}
\centering
\includegraphics[width=\linewidth]{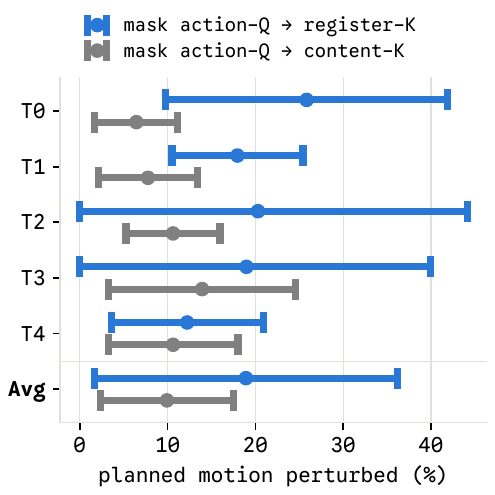}
\caption{\textbf{Register masking perturbs trajectories more than content masking.} On RoboLab \myttt{T0--4}, masking action-query (Q) $\rightarrow$ image-key (K) attention causes mean motion changes of $\sim$\rev{1}9\% for {\setlength{\fboxsep}{0pt}\colorbox{cyan!25}{action-register attentions}} and $\sim8\%$ for {\setlength{\fboxsep}{0pt}\colorbox{gray!25}{action-content attentions}}.}
\label{fig:motion_perturbed}
\end{minipage}
\end{figure}
\vspace{-0.5cm}
\begin{figure}[ht!]
\centering
\includegraphics[width=0.99\linewidth]{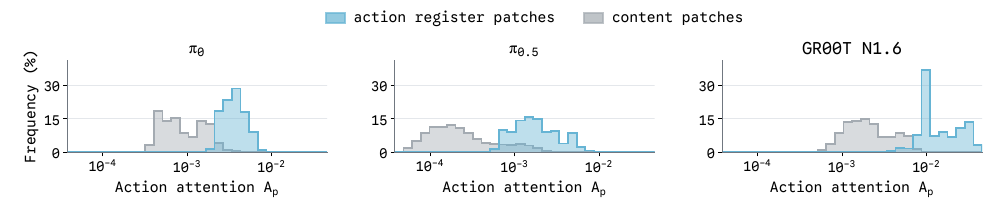}
\vspace{-0.25cm}
\caption{\textbf{\rev{Candidate register patches, which contain all sites of}~\cref{fig:register_locations} \rev{but one,} receive higher attention per patch than content patches.} Distributions of $A_p$ on RoboLab \myttt{CondimentsInBin} for three policies.}
\label{fig:att_histogram}
\end{figure}

\textbf{What are the characteristics of register-like tokens in VLAs?}
Following the register phenomenon in ViTs~\citep{darcet2024registers}, we look for image tokens that receive unusually high attention from action tokens despite lying in visually uninformative regions. Across these three policies, for each image patch $p$, we measure the cross-attention $\alpha_{a\to p}$ it receives from the action-token queries $\mathcal{A}$, averaged over all heads $N_h$, all transformer layers $L$, and all denoising steps $N$, as $A_p$:
\begin{equation}
A_p \;=\; \frac{1}{|\mathcal{A}|\,N_h\,L\,N}
\sum_{a\in\mathcal{A}}\sum_{h=1}^{N_h}\sum_{l=1}^{L}\sum_{n=1}^{N}
\alpha^{(h,l,n)}_{a\to p}.
\label{eq:heatmap}
\end{equation}
The heatmaps in~\cref{fig:reg_visual} reveal high-attention, low-information patches, which we call \textbf{candidate action registers} \rev{(the padding borders for $\pi_0$ and $\pi_{0.5}$, and a one-token frame around the input image for GR00T N1.6)}; the remaining image tokens form the content set $\mathcal{C}$. In $\pi_{0.5}$, \rev{these patches} receive $60\%$ of visual attention from action queries and account for $99.7\%$ of the top-$1\%$ most-attended patches (\cref{fig:att_histogram}). Unlike ViT registers, their value-vector norms are comparable to ordinary image tokens. We therefore identify registers by attention concentration and \textbf{keep their locations fixed for all visual input, even across different tasks}\rev{. Specifically, the final action registers $\mathcal{R}$ are the locations that rank among the $10\%$ most-attended patches in all six RoboLab tasks (\cref{fig:register_locations}). All main steering experiments and the masking of~\cref{fig:motion_perturbed} use exactly these locations}. \rev{\Cref{sec:register_task_stability} verifies the fixed selection of the tokens $\mathcal{R}$ and their recurrence across tasks,~\cref{sec:register_viewpoint} checks the high-attention locations under another camera view, and~\cref{sec:register_effect} provides further ablations.}

\textbf{Do action registers affect the planned motion?}
High attention or norm alone may not establish a token's influence on the policy's output. Therefore, we test the registers by masking action-query\,$\to$\,image-key attention in the frozen $\pi_{0.5}$ policy. We set the corresponding pre-softmax logits to $-\infty$ across all layers and denoising steps, comparing register tokens $\mathcal{R}$ with content tokens $\mathcal{C}$. We measure the relative $\ell_2$ change between masked and unmasked action chunks after mapping them to 3D EE trajectories with FK. Despite $\lvert\mathcal{R}\rvert\ll\lvert\mathcal{C}\rvert$, register masking perturbs motion by $\sim$\rev{1}9\% across five RoboLab tasks, versus $\sim8\%$ for content masking (\cref{fig:motion_perturbed}\rev{, including per-task deviations}). We also perform count-matched comparisons \rev{with candidate action registers} in~\cref{fig:ablation_masked_tokens}, showing a similar trend of action registers \rev{perturbing the motion more}.

\begin{table}[ht!]
\footnotesize
\setlength{\tabcolsep}{1.9pt}
\centering

\caption{\textbf{\myttt{RegiSteer} steering achieves the most placements with low transport jerk.} Steering channels for frozen $\pi_{0.5}$, evaluated on an empty table (single chunk) and RoboLab \myttt{CondimentsInBin} (multiple chunks), with 10 shared seeds \rev{and 5 rollouts each}. \textbf{Gain}: commanded-direction EE displacement per chunk, normalized by unsteered drift; negative values indicate opposite motion. \textbf{Alignment}: cosine similarity of commanded and predicted motion. \textbf{Jerk (EE/Rest)}: mean jerk of the EE and remaining arm joints during transport (m/s$^3$). \textbf{Placed}: objects placed per episode. Gain/alignment are omitted for the base policy; --- denotes no successful grasp for jerk.}

\begin{tabular}{r|cc|ccc}
\toprule
& \multicolumn{2}{c|}{Single-chunk, empty table} & \multicolumn{3}{c}{Multi-chunk, cluttered table} \\
Control channel & Gain $\uparrow$ & Alignment $\uparrow$ & Jerk (EE) $\downarrow$ & Jerk (Rest) $\downarrow$ & Placed $\uparrow$ \\
\hline
\rowcolor{gray!15} Base (no steering) & --- & --- & 
6.24 $\pm$1.28 &
5.74 $\pm$2.36 &
0.60 $\pm$0.60
\\
\rowcolor{gray!15} \rev{Base, decomposed prompts} & \rev{---} & \rev{---} &
\rev{5.21 $\pm$1.88} &
\rev{5.84 $\pm$2.62} &
\rev{0.50 $\pm$0.50}
\\
\hline
Concat $\delta$ to inputs~\citep{sohn2023visual} &
7.62 $\pm$23.3 &
0.140 $\pm$0.610 &
--- &
--- &
0
\\
Residual $\delta$ to content~\citep{das2023learning} &
1.46 $\pm$2.6 &
0.620 $\pm$0.340 &
6.27 $\pm$0.48 &
5.91 $\pm$0.72 &
0.20 $\pm$0.20
\\
\rev{Concept neurons~\citep{haon2025mechanistic}} &
\rev{0.22 $\pm$0.96} &
\rev{0.213 $\pm$0.611} &
\rev{---} &
\rev{---} &
\rev{0}
\\
DynaGuide~\citep{du2025dynaguide} &
2.79 $\pm$4.04 &
0.332 $\pm$0.508 &
49.82 $\pm$12.45 &
45.31 $\pm$12.97 &
0
\\
DSRL~\citep{wagenmaker2025steering} &
5.81 $\pm$4.03 &
0.892 $\pm$0.139 &
13.63 $\pm$11.70 &
8.86 $\pm$6.91 &
0
\\
FRS (analytic)~\citep{tang2026frs} &
3.43 $\pm$16.3 &
0.086 $\pm$0.575 &
--- &
--- &
0
\\
FRS (nudge)~\citep{tang2026frs} &
2.08 $\pm$1.08 &
0.971 $\pm$0.027 &
5.71 $\pm$1.00 &
5.33 $\pm$1.28 &
0.60 $\pm$0.60
\\
$\zeta$-controller~\citep{buurmeijer2026observing} &
0.46 $\pm$0.85 &
0.310 $\pm$0.504 &
4.77 $\pm$2.16&
3.77 $\pm$1.03&
0.20 $\pm$0.20
\\
OmniGuide~\citep{song2026omniguide} &
4.23 $\pm$4.07 &
0.635 $\pm$0.387 &
23.69 $\pm$10.49 &
22.88 $\pm$7.00 &
0.50 $\pm$0.50
\\
Flow Control~\citep{kao2026flow} &
3.31 $\pm$2.41 &
0.815 $\pm$0.242 &
6.61 $\pm$1.92 &
6.50 $\pm$2.65 &
0.80 $\pm$0.49
\\
\rowcolor{cyan!15} Add $\delta$ \textbf{on registers (\myttt{RegiSteer})} &
7.16 $\pm$8.0 &
0.880 $\pm$0.210 &
{4.76} $\pm$1.09 &
{4.77} $\pm$0.44 &
{2.46} $\pm$0.50
\\
\hline
\rowcolor{gray!15}\rev{Residual $\delta$ to actions (residual IK-EE)} &
\rev{9.12} &
\rev{0.903} &
\rev{6.31 $\pm$1.33} &
\rev{5.80 $\pm$2.41} &
\rev{0.50 $\pm$0.50}
\\
\rowcolor{gray!15}IK-EE &
30.69 &
0.920 &
6.11 $\pm$2.76 &
7.67 $\pm$2.30 &
2.08 $\pm$0.73
\\
\bottomrule
\end{tabular}
\label{tab:channels}
\end{table}

\textbf{Why not steer through other channels?}
We compare register offsets against alternative steering channels in~\cref{tab:channels}, evaluated on a challenging \myttt{CondimentsInBin} task from RoboLab. All methods receive identical waypoints and use the same frozen $\pi_{0.5}$ policy, differing only in how the guidance is imposed. \myttt{RegiSteer} achieves strong steering with low jerk and the highest object count.

\rev{As a straightforward method, giving the base policy one prompt per object barely changes its placements (\cref{tab:channels,tab:decomposed_main}), in line with~\citet{chen2026steerable}, who find that subtasks alone are not a viable interface for directing a low-level VLA.} Among general-purpose methods, prompt tuning~\citep{sohn2023visual} concatenates new tokens, inducing large but inconsistent motions, while residual prompting~\citep{das2023learning} applies a shared residual to content tokens $\mathcal{C}$ and steers more weakly, consistent with~\cref{fig:motion_perturbed}. \rev{A residual on the output action chunk, optimized with the same loss, steers strongly but is invisible to the policy, whose next chunk pulls back toward its own plan, so it places fewer objects}. Among robotics-specific methods, DynaGuide~\citep{du2025dynaguide}, with its dynamic model retrained on RoboLab, captures dominant arm motion but misses subtle object interactions, leading to jerky transport. DSRL~\citep{wagenmaker2025steering} optimizes the initial diffusion noise, providing strong control but often changing the overall behavior rather than locally correcting it, which increases jerk and manipulation failures. FRS~\citep{tang2026frs} reverses a reference action through the flow: our \emph{analytic} variant uses a Cartesian-servo reference which does not work, whereas smaller perturbations of the policy's own actions in the \emph{nudge} variant steer more weakly. The $\zeta$-controller~\citep{buurmeijer2026observing} minimizes activation perturbations, preserving smoothness but limiting steering strength. OmniGuide~\citep{song2026omniguide} steers strongly but with high jerk, often dropping objects. Flow Control~\citep{kao2026flow} modifies the initial flow condition, but its influence fades after the policy commits, limiting repeated corrections during transport. \rev{Concept-neuron steering~\citep{haon2025mechanistic}, which selects FFN neurons by projecting their value vectors onto six direction words and sets their activations to a fixed value, gives no reliable directional control}. Finally, IK-EE directly converts Cartesian guidance to arm motion, achieving strong alignment and the largest gain, but bypasses the VLA's free-space coordination and incurs higher jerk. \myttt{RegiSteer} places more objects with low jerk. We therefore utilize IK-EE, FRS, and Flow Control, the three strongest baselines by placement count, for the broader RoboLab comparison (\cref{fig:robolab_summarized}).

\subsection{\myttt{RegiSteer}}
\label{sec:registeer}

At rollout timestep $t$, \myttt{RegiSteer} takes observation $\vo_t$, instruction $\ell$, and target waypoint $\vp_j^\star$ to produce a steered action chunk $\va_{t:t+H-1}$ with the policy frozen (\cref{fig:teaser0}). We next describe how we obtain the waypoint sequences ${\vp_j^\star}$ and optimize the register residual $\delta$.

\textbf{From waypoints to steering directions.}
Sparse spatial guidance, such as waypoints and trajectory sketches, has been widely used to guide robot policies and can be obtained from perception systems or higher-level foundation models~\citep{gu2024rttrajectory,yuan2024robopoint,tang2024kalie,gemini2026robotics_er15,tang2026frs}. \myttt{RegiSteer} requires only sparse 3D waypoints for free-space motion, leaving grasping, release, and detailed arm motion to the VLA, and remains robust to waypoint noise (\cref{tab:noise_robustness}). Since the VLAs already operate on multi-view observations, these waypoints can be obtained using standard multi-view geometry. In our experiments, we triangulate object locations from multi-view masks and generate a sparse waypoint sequence $\{\vp_j^\star\}$ once at the start of each task. We explain waypoint-generation details further in~\cref{sec:waypoint_assignment}.

At rollout timestep $t$, the current waypoint $\vp_j^\star$ and joint configuration $\vq_t$ define the direction $d_t^\star$:
\begin{equation}
    d_t^\star
    =
    \frac{
        \vp_j^\star - f_{\mathrm{EE}}(\vq_t)
    }{
        \left\|
        \vp_j^\star - f_{\mathrm{EE}}(\vq_t)
        \right\|
    }.
    \label{eq:desired-direction}
\end{equation}
While rollout timestep $t$ advances during task completion, the waypoint index $j$ remains fixed until $\vp_j^\star$ is reached; we then increment $j$ and steer toward the next waypoint. Near the target object, we stop steering and rely on the VLA's learned grasping prior.

\textbf{Steering through action registers.}
At timestep $t$, the vision encoder $E$ produces $S$ tokens for each of $V$ camera views, $\ve_t=E(\vI_t)\in\R^{V\times S\times d}$. To the outputs of vision encoder $\ve_t$, we add a residual $\delta\in\R^{V\times d}$ at the \rev{fixed} action registers $\mathcal{R}$ identified in~\cref{sec:identifying_registers} \rev{(\cref{fig:register_locations})}:
\begin{equation}
    \tilde{\ve}_{t,s}
    =
    \begin{cases}
        \ve_{t,s}+\delta^{(v(s))}, & s\in\mathcal{R},\\
        \ve_{t,s}, & s\notin\mathcal{R},
    \end{cases}
    \label{eq:register-residual}
\end{equation}
Here $s$ indexes the $VS$ image tokens and $v(s)$ denotes the camera view; registers in each view share a residual. The VLM maps these tokens to $\tilde{\vh}_t=\phi(\tilde{\ve}_t,\ell;\vq_t)$ as in~\cref{eq:vlm-backbone}, shared by all $N$ denoising or flow steps, which produce the action chunk $\va_{t:t+H-1}(\delta)$ as in~\cref{eq:action-head-denoising}.

We approximate the chunk's EE displacement as $\Delta\vp_t(\delta)\approx\mJ_{\mathrm{EE}}(\vq_t)\mS(\va_{t+H-1}(\delta)-\va_t(\delta))$, where $\mJ_{\mathrm{EE}}(\vq_t)$ is the EE Jacobian and $\mS\in\R^{n_q\times k}$ is a fixed selection-and-scaling matrix, which extracts the arm joints (excluding the gripper) and converts normalized action differences to joint displacements. Our steering loss is the negative progress along the desired direction, $\mathcal{L}_{\mathrm{steer}}(\delta)=-\langle d_t^\star,\Delta\vp_t(\delta)\rangle$. \rev{The loss can be any differentiable function of the action chunk, and~\cref{sec:steering_objectives} tests speed, gripper, and orientation objectives and their combination}.

A single-step steering update follows the normalized negative gradient,
\begin{equation}
    \vg_t
    =
    -\left.
    \nabla_{\delta}
    \mathcal{L}_{\mathrm{steer}}(\delta)
    \right|_{\delta=\mathbf{0}},
    \qquad
    \delta_t
    =
    \frac{\vg_t}{\lVert\vg_t\rVert_F}.
    \label{eq:steering-grad}
\end{equation}
To compute this gradient, we unroll the $N$ denoising or flow steps in~\cref{eq:action-head-denoising} and backpropagate $\mathcal{L}_{\mathrm{steer}}$ through the generated action chunk to $\delta$. A single backward pass gives $\delta_t$, which we apply to generate the steered action chunk and recompute at the next policy query. If the gradient vanishes, we set $\delta_t=0$. All policy weights remain frozen.

\section{Results}
\label{sec:results}
We evaluate \myttt{RegiSteer} on generalist and specialist policies, test noisy guidance and safety constraints, and demonstrate physical-robot steering. Additional ablations and quantitative results appear in the Appendix.

\subsection{Simulation results}
\label{sec:simulation}

\begin{figure}[t!]
\centering
\includegraphics[width=1.0\linewidth]{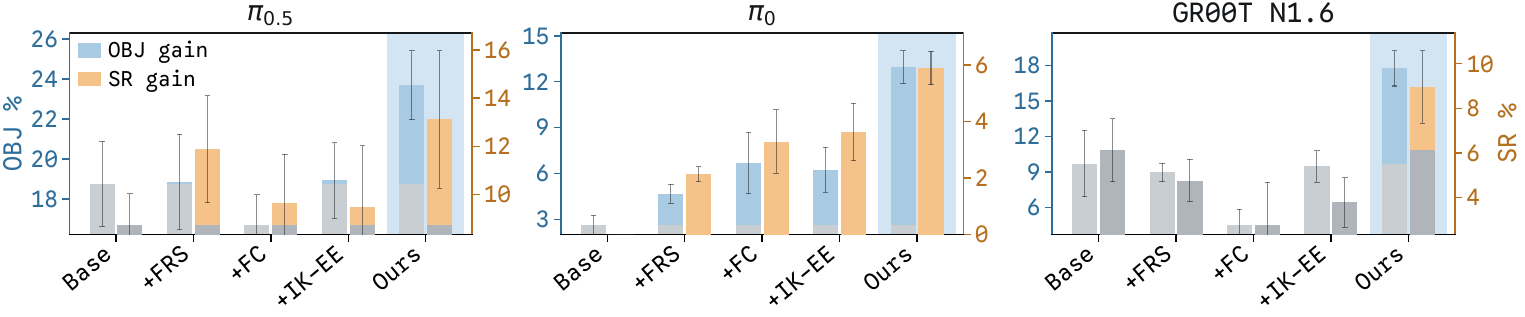}
\caption{\textbf{Register steering improves object placement and task success across all three generalist policies.} Results on 120 RoboLab tasks~\citep{yang2026robolab}, with gains over the base model highlighted. OBJ\% measures target-object placement, while SR\% requires task completion, often involving multiple objects. Methods share six seeds per task. Error bars propagate category-level variation (\cref{tab:robolab_detailed}).}
\label{fig:robolab_summarized}
\end{figure}

\textbf{Generalist policies.}
We evaluate FRS, Flow Control, IK-EE, and \myttt{RegiSteer} on 120 RoboLab tasks~\citep{yang2026robolab}, using $\pi_{0.5}$, $\pi_0$, and GR00T N1.6 on the DROID embodiment~\citep{khazatsky2024droid}. \myttt{RegiSteer} improves object placement across all three policies (\cref{fig:robolab_summarized,fig:teaser_visual}). For $\pi_{0.5}$, relational object placement rises from $15.8\%$ to $21.7\%$ and success from $3.4\%$ to $6.5\%$. For $\pi_0$, relational placement rises from $1.8\%$ to $16.1\%$. GR00T N1.6 reaches $32.0\%$ placement on complex tasks, versus $7.2\%$ for its base policy (\cref{tab:robolab_detailed}). Across the 18 policy--category cells of~\cref{tab:robolab_detailed}, \myttt{RegiSteer} attains the highest OBJ\% in 17 and ties Flow Control in the remaining one. \rev{It also places more objects than IK-EE in every cell, with $p\leq0.018$ per policy over the 120 tasks (\cref{sec:statistical_tests}).} SR\% gains are less uniform, as SR requires completing every placement in a task. Category results and qualitative comparisons appear in~\cref{sec:robolab_detailed,sec:robolab_qualitative}.

\begin{figure}[t!]
\centering
\includegraphics[width=1.0\linewidth]{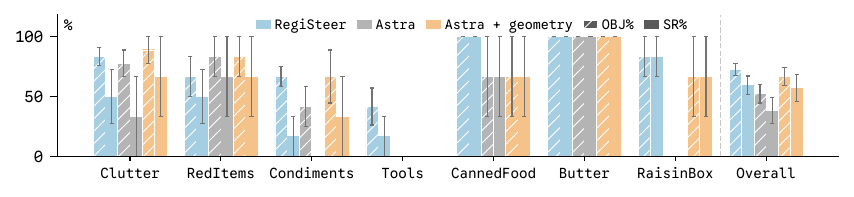}

\caption{\textbf{\myttt{RegiSteer} places more objects and completes more tasks than Astra, as an end-to-end policy (high reasoning)\rev{. With the same geometric inputs, Astra becomes comparable}.} On seven RoboLab tasks~\citep{yang2026robolab}, \myttt{RegiSteer} reaches $72.6\%$ OBJ / $59.5\%$ SR versus $52.4\%$ / $38.1\%$ \rev{for Astra and $66.7\%$ / $57.1\%$ for Astra with the same geometric inputs (Astra + geometry)}. Error bars show standard error across six trials per task \rev{for \myttt{RegiSteer} and three for each Astra variant}. Task-wise results appear in~\cref{sec:astra_comparison}.}
\label{fig:robolab_astra}
\end{figure}

In addition, we compare $\pi_{0.5}$+\myttt{RegiSteer} with GPT-6-Astra (high reasoning)~\citep{openai2026gpt6astra} as an agentic end-to-end policy on seven challenging RoboLab tasks, using six trials per task for \myttt{RegiSteer} and three for Astra. \myttt{RegiSteer} leads by 20.2 percentage points in object placement and 21.4 in success rate (\cref{fig:robolab_astra}). \rev{With the same geometric inputs, Astra improves to $66.7\%$ / $57.1\%$ and becomes comparable to \myttt{RegiSteer}, but needs 38\,s per decision instead of 177\,ms. We also do subtask-level prompting with per-object prompts, but it adds only 2.4 OBJ points to $\pi_{0.5}$ (\cref{tab:decomposed_main}}). We provide further details and task names in~\cref{sec:astra_comparison}.

\textbf{Specialist policies.} We test suite-finetuned OpenVLA~\citep{kim2025openvla} on LIBERO~\citep{liu2023libero}. Because \myttt{RegiSteer} acts before action decoding, it also applies to this autoregressive (AR) policy. OpenVLA predicts discrete action-bin probabilities and executes the highest-probability bin. We use their probability-weighted average to compute steering gradients through this non-differentiable selection, retaining the discrete decoder for execution.

\newcommand{\na}{\cellcolor{black!8}\textcolor{black!60}{\textsc{n/a}}}
\begin{table}[ht!]
\centering
{\revisioncolor
\caption{\rev{\textbf{Decomposed prompts barely help, whereas \myttt{RegiSteer} helps much more.} We report OBJ\% / SR\% of $\pi_{0.5}$ on the seven tasks of~\cref{fig:robolab_astra}, with details in~\cref{sec:decomposed_prompts}.}}
\label{tab:decomposed_main}
\small
\begin{tabular}{rcc}
\toprule
OBJ / SR (\%) & Compound instruction & Decomposed prompts \\
\midrule
$\pi_{0.5}$ & 28.6 / 9.5 & 31.0 / 11.9 \\
\rowcolor{cyan!15} $\pi_{0.5}$+\myttt{RegiSteer} & \textbf{72.6 / 59.5} & \textbf{73.8 / 61.9} \\
\bottomrule
\end{tabular}\par}

\vspace{2mm}
\caption{\textbf{Register steering recovers $65\%$ success after object relocation.} SR\% for suite-finetuned OpenVLA~\citep{kim2025openvla} on LIBERO~\citep{liu2023libero} and LIBERO-PRO \myttt{swap}~\citep{zhou2025liberopro}. Methods share checkpoints and five seeds per task, differing only in free-space control. FRS and Flow Control require diffusion/flow action generation and cannot use the AR decoder.}
\label{tab:openvla_libero_eval}
\footnotesize
\setlength{\tabcolsep}{4.5pt}
\begin{tabular}{rc|ccccc}
\toprule
& \multicolumn{1}{c|}{LIBERO}
& \multicolumn{5}{c}{LIBERO+\myttt{swap} (LIBERO-PRO)} \\
\cline{2-7}
Suite
& Base
& Base
& \myttt{RegiSteer}
& IK-EE
& FRS
& Flow Control \\
\hline
Object  & 70.0 $\pm$ 6.5 & 0.0 $\pm$ 0.0 & \cellcolor{cyan!15} \textbf{85.0 $\pm$ 8.0} & 80.0 $\pm$ 8.9 & \na & \na \\
Spatial & 78.0 $\pm$ 5.9 & 0.0 $\pm$ 0.0 & \cellcolor{cyan!15} 85.0 $\pm$ 8.0 & \textbf{90.0 $\pm$ 6.7} & \na & \na \\
Goal    & 78.0 $\pm$ 5.9 & 0.0 $\pm$ 0.0 & \cellcolor{cyan!15} \textbf{50.0 $\pm$ 11.2} & 35.0 $\pm$ 10.7 & \na & \na \\
10      & 64.0 $\pm$ 6.8 & 0.0 $\pm$ 0.0 & \cellcolor{cyan!15} \textbf{40.0 $\pm$ 11.0} & 35.0 $\pm$ 10.7 & \na & \na \\
\hline
Overall & 72.5 $\pm$ 3.1 & 0.0 $\pm$ 0.0 & \cellcolor{cyan!15} \textbf{65.0 $\pm$ 4.8} & 60.0 $\pm$ 4.7 & \na & \na \\
\bottomrule
\end{tabular}
\end{table}

\begin{figure}[ht!]
\centering
\includegraphics[width=1.0\linewidth]{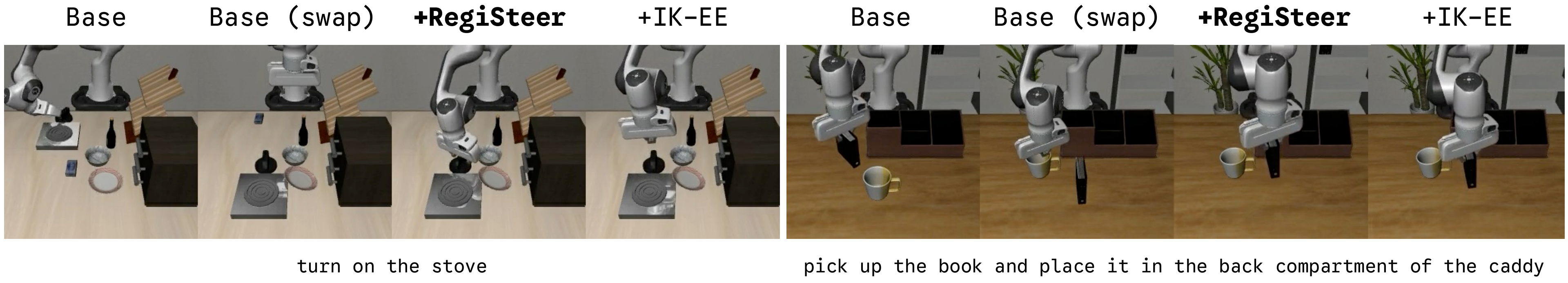}
\caption{\textbf{\myttt{RegiSteer} redirects OpenVLA while preserving learned interactions.} Original LIBERO and LIBERO-PRO \myttt{swap} tasks. Relocating the stove knob and book exposes the base policy's bias toward training-time locations.}
\label{fig:libero_visuals}
\end{figure}

LIBERO-PRO \myttt{swap}~\citep{zhou2025liberopro} relocates objects, reducing base-policy success from $72.5\%$ to $0\%$. \myttt{RegiSteer} recovers $65\%$ with frozen weights (\cref{tab:openvla_libero_eval}), redirecting OpenVLA while preserving interactions such as grasping and knob rotation (\cref{fig:libero_visuals}). It also exceeds IK-EE overall ($65.0\%$ vs.\ $60.0\%$\rev{, not significant, \cref{sec:statistical_tests}}), most clearly on Goal, while IK-EE is higher on Spatial. Additional comparisons appear in~\cref{sec:libero_qualitative}. \rev{We further emphasize that other steering methods such as Flow Control and FRS are not applicable on AR policies.}

\subsection{Ablation studies}
\label{sec:ablations}

We test waypoint noise and safety constraints below. Register ablations, runtime, and linear probes appear in~\cref{sec:which_tokens,sec:which-policies,sec:linear_probe}, \rev{and~\cref{sec:registeer_runtime} also tests placement with the simulator clock running}.

\begin{figure}[t!]
\centering
\includegraphics[width=0.9\linewidth]{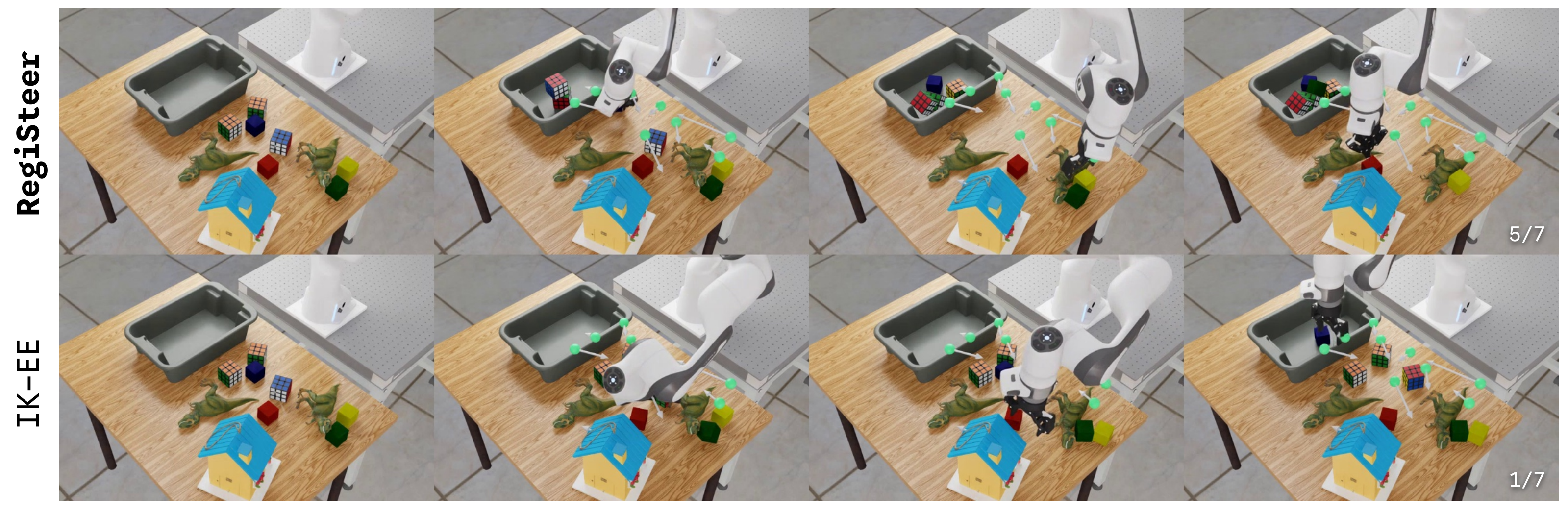}
\caption{\textbf{\myttt{RegiSteer} retains visual feedback under noisy guidance.} $\pi_{0.5}$ rollouts on \myttt{CubesAndBlocksInBin} at $\sigma=8$\,cm. Green orbs mark original waypoints and white arrows their noisy offsets.}
\label{fig:waypoint_noise}
\end{figure}

\textbf{Robustness to noisy waypoints.}
\myttt{RegiSteer} places more objects than IK-EE at both nonzero noise levels in all three tasks (\cref{tab:noise_robustness,fig:waypoint_noise}), \rev{with $p=0.021$ in a paired permutation test over the 60 noisy episodes}. IK-EE directly tracks the noisy Cartesian target, whereas register steering only biases a policy that remains conditioned on the current images, so its visual feedback can compensate for inaccurate guidance.

\rev{\textbf{Motion planning and perceived waypoints.}
A collision-free cuRobo planner~\citep{sundaralingam2023curobo} that uses the exact scene geometry and, like \myttt{RegiSteer}, hands off to $\pi_{0.5}$ behaves like IK-EE under noise on the three tasks of~\cref{tab:noise_robustness} (\cref{tab:planner}). When the waypoints come from Grounded-SAM~2 masks~\citep{ren2024grounded,ravi2025sam2}, which shift them by 2.3\,cm on average, \myttt{RegiSteer} keeps its lead}.

\begin{table}[t!]
\centering
\caption{\textbf{Register steering tolerates waypoint noise better than IK-EE.} Objects placed at localization noise $\sigma$ on three cluttered RoboLab tasks, using 10 shared seeds per task.}
\label{tab:noise_robustness}
\small
\setlength{\tabcolsep}{5pt}
\begin{tabular}{r|cc|cc|cc}
\toprule
& \multicolumn{2}{c|}{\myttt{BlocksInBin}}
& \multicolumn{2}{c|}{\myttt{CubesAndBlocksInBin}}
& \multicolumn{2}{c}{\myttt{CondimentsInBin}} \\
\cline{2-7}
$\sigma$ (cm) & \myttt{RegiSteer} & IK-EE & \myttt{RegiSteer} & IK-EE & \myttt{RegiSteer} & IK-EE \\
\hline
0  & \cellcolor{cyan!15}\textbf{3.30 $\pm$ 0.64} & 3.00 $\pm$ 1.34
   & \cellcolor{cyan!15}4.90 $\pm$ 0.54          & \textbf{5.60 $\pm$ 1.50}
   & \cellcolor{cyan!15}2.20 $\pm$ 0.60          & 2.20 $\pm$ 0.75 \\
8  & \cellcolor{cyan!15}\textbf{1.70 $\pm$ 0.64} & 1.20 $\pm$ 0.75
   & \cellcolor{cyan!15}\textbf{2.70 $\pm$ 1.19} & 2.00 $\pm$ 1.55
   & \cellcolor{cyan!15}\textbf{0.40 $\pm$ 0.40} & 0.00 $\pm$ 0.00 \\
16 & \cellcolor{cyan!15}\textbf{0.70 $\pm$ 0.64} & 0.30 $\pm$ 0.30
   & \cellcolor{cyan!15}\textbf{0.90 $\pm$ 0.70} & 0.80 $\pm$ 0.80
   & \cellcolor{cyan!15}\textbf{0.30 $\pm$ 0.30} & 0.00 $\pm$ 0.00 \\
\bottomrule
\end{tabular}

\vspace{2mm}
{\revisioncolor
\caption{\rev{\textbf{Register steering leads a planner under noisy or perceived waypoints.} The left part shows objects placed per episode on the three tasks of~\cref{tab:noise_robustness}, and the right part shows OBJ\% / SR\% on the seven tasks of~\cref{fig:robolab_astra}.}}
\label{tab:planner}
\small
\setlength{\tabcolsep}{5pt}
\begin{tabular}{r|cc|cc}
\toprule
& \multicolumn{2}{c|}{Mean over three tasks, $\sigma$ (cm)} & \multicolumn{2}{c}{Seven tasks, OBJ\% / SR\%} \\
Method & 8 & 16 & Simulator masks & Segmentation masks \\
\hline
IK-EE & 1.07 & 0.37 & 51.2 / 33.3 & 46.4 / 28.6 \\
Planner (cuRobo) & 1.17 & 0.40 & 57.1 / 40.5 & 48.8 / 33.3 \\
\myttt{RegiSteer} & \cellcolor{cyan!15}\textbf{1.60} & \cellcolor{cyan!15}\textbf{0.63} & \cellcolor{cyan!15}\textbf{72.6 / 59.5} & \cellcolor{cyan!15}\textbf{69.0 / 54.8} \\
\bottomrule
\end{tabular}\par}
\end{table}

\begin{figure}[ht!]
\centering
\includegraphics[width=0.95\linewidth]{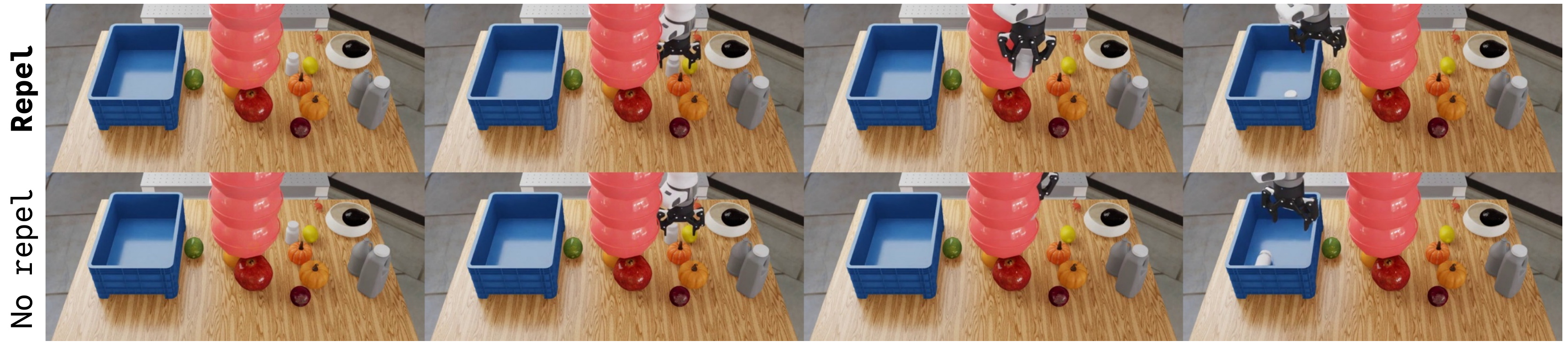}
\caption{\textbf{Repulsion steers the EE away from the keep-out region.} On \myttt{ClutterPlasticTask} with $\pi_{0.5}$, both variants place the bottle successfully. Repulsion avoids the red region above the apple.}
\label{fig:repel}
\end{figure}

\textbf{Enforcing stay-away safety constraints.}
\myttt{RegiSteer} supports differentiable safety constraints without retraining. For spherical keep-out regions with centers $\mathbf c_k$ and radii $r_k$, we add $\textstyle \mathcal{L}_{\mathrm{repel}}=\sum_{j,k}\mathrm{ReLU}(r_k-\|\vp_j(\delta)-\mathbf c_k\|)^2$ to $\mathcal{L}_{\mathrm{steer}}$, where $\vp_j(\delta)$ is a predicted EE position. This reduces steps inside the region from \rev{$9.7\%$} to \rev{$2.8\%$} and increases closest approach from $2.7$ to \rev{$5.3$}\,cm \rev{on average over four seeds and two tasks (\myttt{ClutterPlasticTask}, \myttt{CubesAndBlocksInBin}),} while preserving success in this demonstration (\cref{fig:repel}).

\subsection{Real-world demonstrations}
\label{sec:realworld}

We deploy \myttt{RegiSteer} on an SO-101 arm with MolmoAct2~\citep{fang2026molmoact2}, two RGB cameras, and remote H200 inference, using the same register-identification procedure. Rather than optimizing for individual waypoints, we pre-compute six reusable residuals $\{\delta_u\}$ corresponding to Cartesian directions $u\in\{\pm\hat{x},\pm\hat{y},\pm\hat{z}\}$. Each residual is optimized offline to induce a $100$\,mm EE endpoint displacement in its target direction, while regularizing joint rates and deviation from the original action chunk. At deployment, steering simply selects and applies the residual for the desired direction, requiring no online optimization or backpropagation and adding ~$0.1\%$ overhead.

\begin{figure}[t!]
\centering
\includegraphics[width=0.99\linewidth]{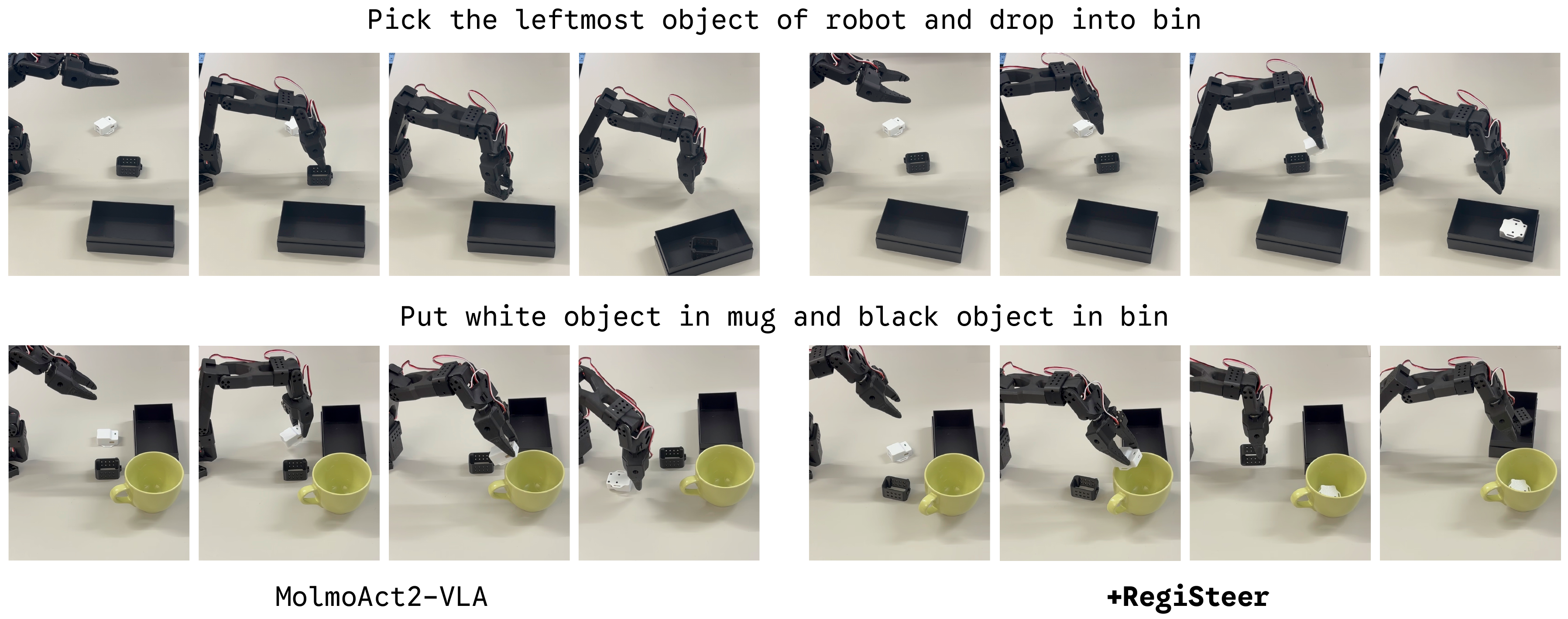}
\caption{\textbf{Pre-computed residuals on action registers, in real-world demonstration.} VLA is MolmoAct2~\citep{fang2026molmoact2} on SO-101 robot. Steering is along $-\hat{x}$ (top) and $+\hat{y}$ (bottom).}
\label{fig:realworld}
\end{figure}

These residuals redirect the robot while preserving MolmoAct2's manipulation behavior (\cref{fig:realworld}). We apply $-\hat{x}$ steering to pick and place the leftmost object, and $+\hat{y}$ steering to place the white object in the mug and the black object in the bin. Across five held-out scenes, the six directional residuals achieve a mean alignment of $0.987$, with at least $0.96$ alignment in every direction and EE displacements of $50$--$95$\,mm. \rev{The online gradient variant also steers the robot ($0.995$ mean alignment, $10$--$25$\,mm per query). On four more tasks, \myttt{RegiSteer} succeeds in 15 of 20 trials, against 8 for MolmoAct2 and 5 for IK-EE ($p=0.004$) with the same waypoints. IK-EE keeps its initial wrist orientation, which MolmoAct2 cannot correct on three tasks (\cref{sec:realworld_details,tab:ik-ee-robot}).}
\section{Conclusion and Discussion}
\label{sec:conclusion}

\myttt{RegiSteer} identifies action registers in VLAs and leverages them for test-time spatial control, while preserving learned visual and manipulation priors across generalist and specialist policies. \rev{Our task-level experiments mainly steer the end effector, and the same registers also steer the wrist, gripper, and speed (\cref{sec:steering_objectives}).} \rev{Pre-computed and online residuals further enable steering on a physical robot.} Beyond steering, we hope our analyses of VLA representations provide insights toward improving future VLA policies.

\textbf{Limitations.} Steering remains bounded by the base VLA’s manipulation capabilities and cannot compensate for absent or unreliable grasping and interaction priors (see RoboLab failures in~\cref{sec:robolab_qualitative}). Our physical experiments were further limited by MolmoAct2’s sensitivity to camera viewpoint and joint backlash in the SO-101. \rev{While these experiments show that register steering transfers to a real robot}, broader evaluation on stable physical embodiments is needed.

\textbf{Future work.} Why action registers emerge remains an open question. $\pi_0$ exhibits them, whereas a closely related PaliGemma-based flow policy~\citep{atreya2025roboarena} does not (\cref{sec:which-policies}). This suggests that factors beyond architecture, potentially including training strategies, may govern their emergence and warrant further investigation.

\ificlrfinal
\section*{Acknowledgments} This project is supported by ETH Augmented Reality Research Lab (\href{https://ethar.ethz.ch}{ETHAR}), in collaboration with \href{https://arvr.google.com}{Google AR \& VR}. Bahri Batuhan Bilecen is supported by the Max Planck ETH Center for Learning Systems.
\fi

\clearpage

\clearpage
\appendix
\raggedbottom
\section{Appendix}
\label{sec:appendix}

\begingroup
\hypersetup{hidelinks}
\setlength{\parskip}{2pt}
\noindent\textbf{Contents}\hfill\textbf{Page}\par
\newcommand{\appendixentry}[2]{%
  \noindent\hyperref[#1]{\makebox[2.5em][l]{\labelcref*{#1}}#2\nobreak\dotfill\pageref*{#1}}\par}
\appendixentry{sec:which_tokens}{Ablations on action registers}
\appendixentry{sec:register_task_stability}{Identifying action registers across tasks}
\appendixentry{sec:register_viewpoint}{Action registers under a different camera view}
\appendixentry{sec:register_effect}{Token count, attention, and value-norm analyses}
\appendixentry{sec:registeer_runtime}{Runtime analysis}
\appendixentry{sec:which-policies}{Which policies develop action registers, and why?}
\appendixentry{sec:linear_probe}{Linear probing on canonical axes}
\appendixentry{sec:waypoint_assignment}{Waypoint assignment}
\appendixentry{sec:realworld_details}{Real-world deployment}
\appendixentry{sec:robolab_detailed}{RoboLab quantitative results}
\appendixentry{sec:robolab_qualitative}{RoboLab qualitative results}
\appendixentry{sec:libero_qualitative}{LIBERO qualitative results}
\appendixentry{sec:astra_comparison}{Direct visual control with Astra}
\appendixentry{sec:additional_baselines}{\rev{Additional baselines and steering objectives}}
\appendixentry{sec:statistical_tests}{\rev{Statistical tests}}
\appendixentry{sec:register_sites}{\rev{Action register sites}}
\appendixentry{sec:ai_disclosure}{AI disclosure information}
\endgroup

\subsection{Ablations on action registers}
\label{sec:which_tokens}

 \newcommand{\tokgrid}[4]{%
  \begin{tikzpicture}[baseline=(current bounding box.center)]
    \draw[step=#3,gray!40,line width=0.2pt] (0,0) grid (#2*#3,-#1*#3);
    \foreach \r/\c in {#4}{\fill[cyan!45] (\c*#3,-\r*#3) rectangle ++(#3,-#3);}
    \draw[gray!70,line width=0.4pt] (0,0) rectangle (#2*#3,-#1*#3);
  \end{tikzpicture}%
}

\rev{Recurring action attention falls} in visually uninformative regions: padded borders for $\pi_0$ and $\pi_{0.5}$, and background edges and corners for GR00T (\cref{fig:register_locations}). We inspect multiple tasks, quantify recurrence, and check another camera view before testing the selected tokens through masking. Their positions stay fixed during steering. We measure attention using~\cref{eq:heatmap}: cross-attention for separate action and image streams, or causal self-attention for a shared sequence.

\begin{figure}[ht!]
\centering
\tiny
\setlength{\tabcolsep}{2pt}
\begin{tabular}{@{}lcccccc@{}}
\toprule
& $\pi_{0.5}$ & $\pi_0$ & GR00T N1.6 & OpenVLA & MolmoAct2 & \myttt{paligemma\_diffusion} \\
\midrule
\textbf{Embodiment} & DROID & DROID & DROID & Franka & SO-101 & DROID \\
\textbf{Type} & Generalist & Generalist & Generalist & Specialist (LIBERO) & Generalist & Generalist \\
\midrule
\textbf{Action registers}
&
\begin{tabular}{@{}c@{}}
\scriptsize exterior \\[1mm]
\tokgrid{16}{16}{0.09}{0/0,0/1,0/9,0/11,0/14,0/15,1/0,1/15,2/15,14/0,14/1,14/15,15/1,15/3,15/4,15/8,15/9,15/10,15/12,15/14,15/15}
\\[2mm]
\scriptsize wrist \\[1mm]
\tokgrid{16}{16}{0.09}{0/1,0/9,2/15,13/15,14/1,15/3,15/5,15/8,15/9,15/11,15/12,15/13,15/14,15/15}
\end{tabular}
&
\begin{tabular}{@{}c@{}}
\scriptsize exterior \\[1mm]
\tokgrid{16}{16}{0.09}{0/15,1/1,1/4,1/15,2/15,13/11,13/15,14/11,14/15,15/0,15/1,15/3,15/11,15/12,15/14,15/15}
\\[2mm]
\scriptsize wrist \\[1mm]
\tokgrid{16}{16}{0.09}{0/0,0/11,1/15,13/12,13/13,13/15,14/3,14/11,14/12,14/15,15/0,15/1,15/3,15/12,15/14,15/15}
\end{tabular}
&
\begin{tabular}{@{}c@{}}
\scriptsize exterior \\[1mm]
\tokgrid{9}{16}{0.11}{0/0,0/1,0/2,0/3,0/4,0/5,0/6,1/0,1/1,1/15,2/0,8/11}
\\[2mm]
\scriptsize wrist \\[1mm]
\tokgrid{9}{16}{0.11}{0/0,1/0,1/15,8/11,8/12,8/13,8/14,8/15}
\end{tabular}
&
\tokgrid{16}{16}{0.13}{0/0,0/1,0/6,0/7,0/13,2/6,4/6,4/7,4/8,7/2,7/6,7/7}
&
\tokgrid{27}{27}{0.075}{18/0,19/0}
&
\textsc{n/a}
\\
\midrule
\textbf{Token grid} & \scriptsize $16\times16$ per view & \scriptsize $16\times16$ per view & \scriptsize $9\times16$ per view & \scriptsize $16\times16$ & \scriptsize $27\times27$ & \scriptsize $16\times16$ \\
\bottomrule
\end{tabular}

\caption{\textbf{Register locations differ across policies and camera inputs. However, they are common across tasks.} For $\pi_0$, $\pi_{0.5}$, and GR00T, cyan marks locations among the top-$10\%$ attention patches in all six tasks, \rev{which lie inside the} padding for the $\pi$ models (\cref{sec:register_task_stability}). \rev{\textbf{These locations form the set $\mathcal{R}$ (action registers), and all main steering experiments use them}. \Cref{tab:register_sites} lists their coordinates. The attention analyses (\cref{fig:att_histogram,fig:register_attention_norms}, \cref{tab:reg-norms,tab:reg-same-arch}, top of~\cref{tab:register_sinks}) and the count-matched masking of~\cref{fig:ablation_masked_tokens} instead use \textbf{the candidate action registers}, which contain the whole padding for the $\pi$ models and a one-token frame for GR00T, and are larger than the set shown here}. Other policies show their identified masks; \myttt{paligemma\_diffusion} has none.}
\label{fig:register_locations}
\end{figure}

\clearpage

\subsubsection{Identifying action registers across tasks}
\label{sec:register_task_stability}

\begin{figure}[H]
\centering
\includegraphics[page=1,width=0.98\linewidth,height=0.42\textheight,keepaspectratio]{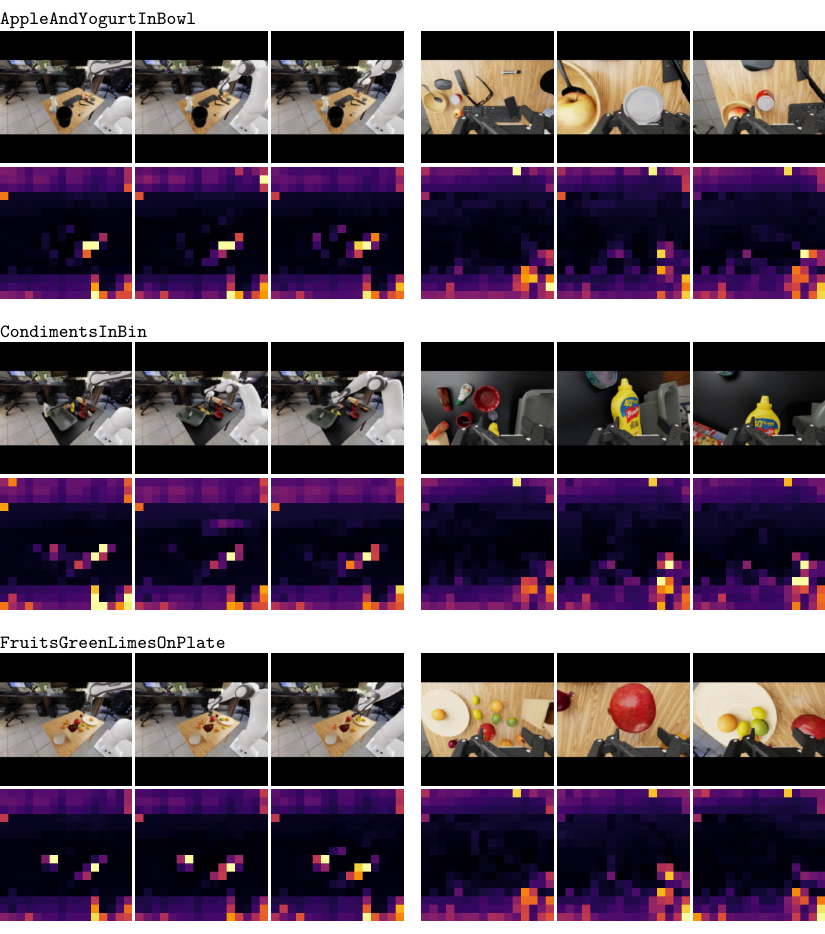}\\[2mm]
\includegraphics[page=2,width=0.98\linewidth,height=0.42\textheight,keepaspectratio]{figures/supp/register_task_stability_pi0.pdf}
\caption{\textbf{$\pi_0$ retains recurring attention locations across different tasks.} Padding bands and an interior cluster coexist with changing scene content. For each task, the left and right triplets show exterior and wrist views, respectively, at the first, middle, and last sampled times. RGB images appear above their action-to-image attention maps.}
\label{fig:register_task_pi0}
\end{figure}

\begin{figure}[H]
\centering
\includegraphics[page=1,width=0.98\linewidth,height=0.42\textheight,keepaspectratio]{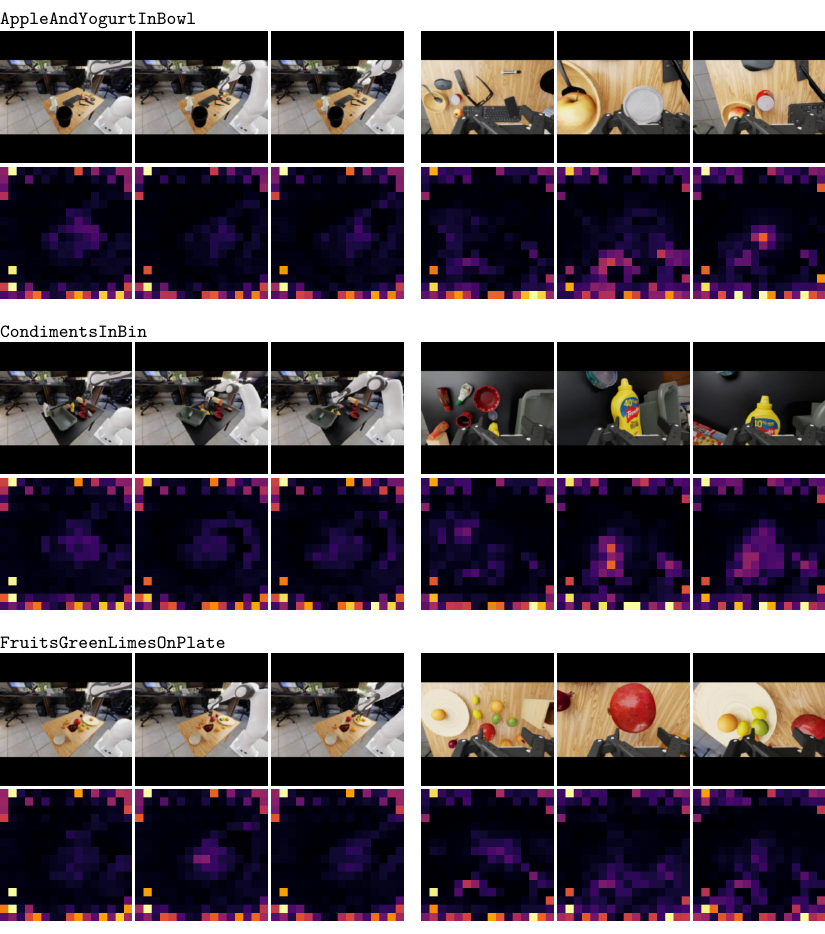}\\[2mm]
\includegraphics[page=2,width=0.98\linewidth,height=0.42\textheight,keepaspectratio]{figures/supp/register_task_stability_pi05.pdf}
\caption{\textbf{$\pi_{0.5}$ maintains attention at padding locations across tasks.} High-attention patches recur along image borders as scene content changes. For each task, the left and right triplets show exterior and wrist views, respectively, at the first, middle, and last sampled times. RGB images appear above their action-to-image attention maps.}
\label{fig:register_task_pi05}
\end{figure}

\begin{figure}[H]
\centering
\includegraphics[page=1,width=0.98\linewidth,height=0.42\textheight,keepaspectratio]{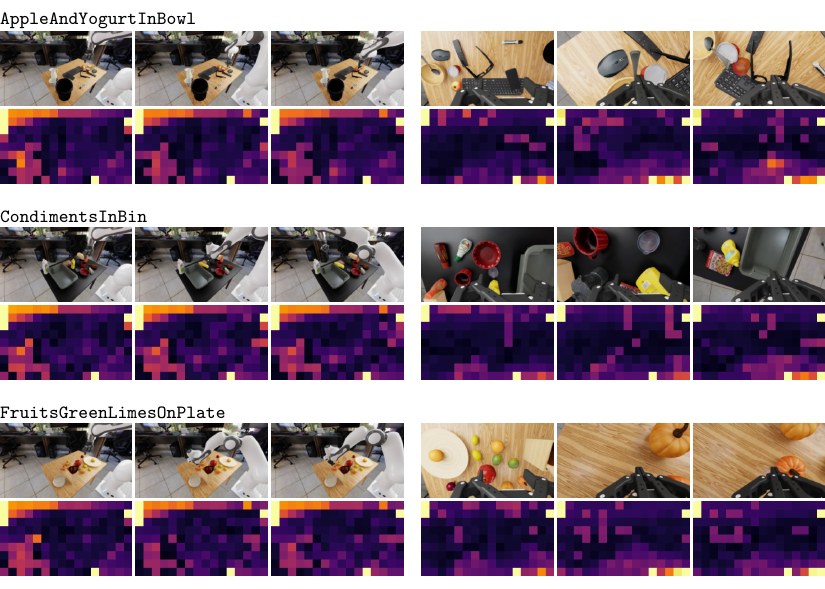}\\[2mm]
\includegraphics[page=2,width=0.98\linewidth,height=0.42\textheight,keepaspectratio]{figures/supp/register_task_stability_gr00t.pdf}
\caption{\textbf{GR00T N1.6 exhibits recurring corner attention across tasks.} Both views retain common high-attention locations, with more variation in the wrist view. For each task, the left and right triplets show exterior and wrist views, respectively, at the first, middle, and last sampled times. RGB images appear above their action-to-image attention maps.}
\label{fig:register_task_gr00t}
\end{figure}

We identify action registers by asking which high-attention image locations recur across tasks despite changes in scene content and robot configuration. Qualitatively, attention maps across six RoboLab tasks show a consistent pattern (\cref{fig:register_task_pi0,fig:register_task_pi05,fig:register_task_gr00t}): high action attention repeatedly concentrates at padded image borders for the $\pi$ models and at background edges and corners for GR00T.

We quantify this recurrence independently for each policy and camera view using the following procedure:
\begin{enumerate}
    \item \textbf{Aggregate attention within each task.}
    We average patch-level action attention over one episode for each of the six tasks.

    \item \textbf{Select high-attention locations.}
    For each task, we retain the top $10\%$ of image patches by attention, corresponding to 26 of 256 patches for the $\pi$ models and 14 of 144 patches for GR00T.

    \item \textbf{Identify shared locations across tasks.}
    We intersect the six task-specific sets and define locations appearing in the top $10\%$ for {every} task as shared high-attention locations.
\end{enumerate}

This procedure yields the locations visualized in~\cref{fig:register_locations}: 16 exterior and 16 wrist patches for $\pi_0$, 21 exterior and 14 wrist patches for $\pi_{0.5}$, and 12 exterior and 8 wrist patches for GR00T. Notably, \textbf{every shared location falls within the visually uninformative regions identified above}. Thus, the locations receiving consistently high action attention are spatially fixed across tasks rather than tracking task-relevant objects or robot configurations.

\rev{\textbf{Relation to the candidate action registers.} The heatmaps of~\cref{sec:identifying_registers} only motivate the procedure, which uses attention alone and restricts no image region. For the $\pi$ models, every shared location lies in the padding. The interior cluster of $\pi_0$ (\cref{fig:register_task_pi0}) is not in the top $10\%$ of all six tasks, so it is not selected. For GR00T, all shared locations but one lie in the one-token frame of the candidate action registers, and the attention analyses count that one as content.}

\rev{\textbf{Other policies.} For OpenVLA we run the same procedure on three randomly chosen LIBERO tasks. For MolmoAct2 we run it on the demonstration images of its repository, and the real-robot rollouts use the resulting mask zero-shot.}

We further quantify the stability of the full top-$10\%$ sets using \textbf{pairwise intersection over union (IoU)}. For each policy and camera view, we compute IoU for all 15 pairs of the six tasks and report the mean and standard deviation in~\cref{tab:register_task_stability}. Across-task IoU ranges from $0.613$ to $0.899$, far above the approximately $0.05$ expected for random subsets of the same size. High action attention therefore concentrates at substantially overlapping image locations across the tested tasks.

\begin{table}[H]
\centering
\small
\caption{\textbf{High-attention locations are consistent across tasks.}
Mean $\pm$ standard deviation of the IoU over the 15 task pairs (random subsets give $\approx 0.05$). Shared sites are in the top $10\%$ of all six tasks (\cref{fig:register_locations}).}
\label{tab:register_task_stability}
\begin{tabular}{rlcc}
\toprule
Policy & View & Across-task IoU & Shared sites \\
\midrule
$\pi_0$ & Exterior & $0.727\pm0.055$ & 16 \\
 & Wrist & $0.819\pm0.046$ & 16 \\
$\pi_{0.5}$ & Exterior & $0.899\pm0.049$ & 21 \\
 & Wrist & $0.784\pm0.071$ & 14 \\
GR00T N1.6 & Exterior & $0.879\pm0.086$ & 12 \\
 & Wrist & $0.613\pm0.075$ & 8 \\
\bottomrule
\end{tabular}
\end{table}

\rev{\textbf{Where $\mathcal{R}$ is used.} The shared locations are the action registers $\mathcal{R}$ (coordinates in~\cref{tab:register_sites}). \textbf{Every main steering experiment and the masking of~\cref{fig:motion_perturbed} use exactly these locations.} Only the attention analyses (\cref{fig:att_histogram,fig:register_attention_norms}, \cref{tab:reg-norms,tab:reg-same-arch}, top of~\cref{tab:register_sinks}) and the count-matched masking of~\cref{fig:ablation_masked_tokens} use the larger candidate action registers. \Cref{tab:register_controls} and the bottom of~\cref{tab:register_sinks} compare $\mathcal{R}$ with other named token sets, and~\cref{tab:padding_vs_content} tests padding in a policy without registers. The six selection tasks are among the 120 RoboLab tasks, and some also appear in~\cref{tab:channels,tab:noise_robustness,tab:planner} or~\cref{fig:robolab_astra}. The mask is the same for every task, and omitting the six tasks changes the OBJ gains of~\cref{tab:robolab_detailed} by at most 0.4 points.}

\clearpage

\clearpage

\clearpage

\FloatBarrier

\clearpage
\subsubsection{Action registers under a different camera view}
\label{sec:register_viewpoint}

We test whether action-register locations remain stable under a change in camera viewpoint. We replace the standard left-shoulder image with RoboLab's right-shoulder view while holding the scene, robot state, instruction, and wrist image fixed. We evaluate three tasks: \myttt{AppleAndYogurtInBowl}, \myttt{CondimentsInBin}, and \myttt{HammersInLeftBin}.

For each scene, we measure the intersection \textbf{over union (IoU) of high-attention register and content locations between the two shoulder views}, averaging attention over three matched noise draws. We select the same number of locations in each view and report the expected IoU of random selections of equal size as a reference.

\begin{table}[H]
\centering
\small
\setlength{\tabcolsep}{5pt}
\caption{\textbf{Register attention is more spatially stable than content attention across camera views.}
Overlap is the IoU of high-attention locations between left- and right-shoulder views, reported as mean $\pm$ standard deviation over three scenes. Chance denotes the expected IoU for random selections of equal size.}
\label{tab:register_viewpoint}
\begin{tabular}{rcccc}
\toprule
 & \multicolumn{2}{c}{Measured overlap} & \multicolumn{2}{c}{Chance overlap} \\
\cmidrule(lr){2-3}\cmidrule(lr){4-5}
Policy & Registers & Content & Registers & Content \\
\midrule
$\pi_0$ & \cellcolor{cyan!15}0.847 $\pm$ 0.049 & 0.216 $\pm$ 0.021 & 0.093 & 0.069 \\
$\pi_{0.5}$ & \cellcolor{cyan!15}0.816 $\pm$ 0.093 & 0.171 $\pm$ 0.020 & 0.093 & 0.069 \\
\myttt{GR00T N1.6} & \cellcolor{cyan!15}1.000 $\pm$ 0.000 & 0.204 $\pm$ 0.065 & 0.311 & 0.021 \\
\bottomrule
\end{tabular}
\end{table}

\begin{figure}[H]
\centering
\includegraphics[width=0.98\linewidth]{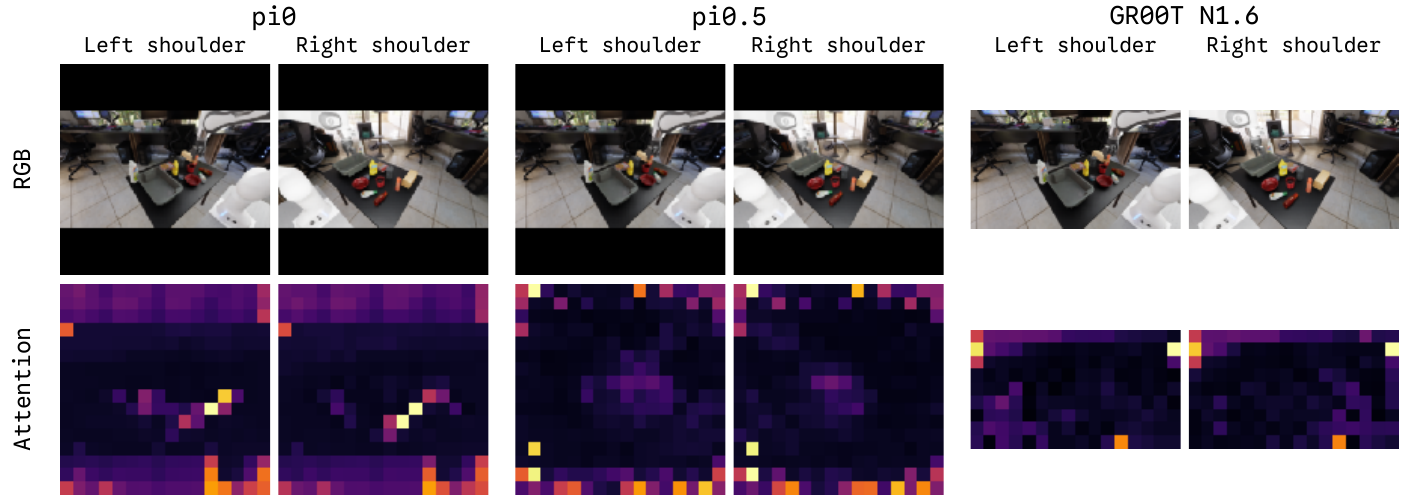}
\caption{\textbf{High attention remains concentrated at similar register locations across shoulder views.}
Paired left- and right-shoulder views of \myttt{CondimentsInBin} for $\pi_0$, $\pi_{0.5}$, and GR00T N1.6, together with their attention maps. Each model uses a shared color scale across the two views.}
\label{fig:register_viewpoint}
\end{figure}

Across all three policies, high-attention register locations remain highly consistent between shoulder views, with IoU of $0.82$--$1.00$, compared with $0.17$--$0.22$ for content locations (\cref{tab:register_viewpoint}). The attention maps in~\cref{fig:register_viewpoint} show the same pattern. Together, these results indicate that register locations are substantially more stable than content-attention locations under this camera-view change.

\FloatBarrier

\clearpage
\subsubsection{Token count, attention, and value-norm analyses}
\label{sec:register_effect}

\begin{figure}[ht!]
\centering
\includegraphics[width=1.0\linewidth]{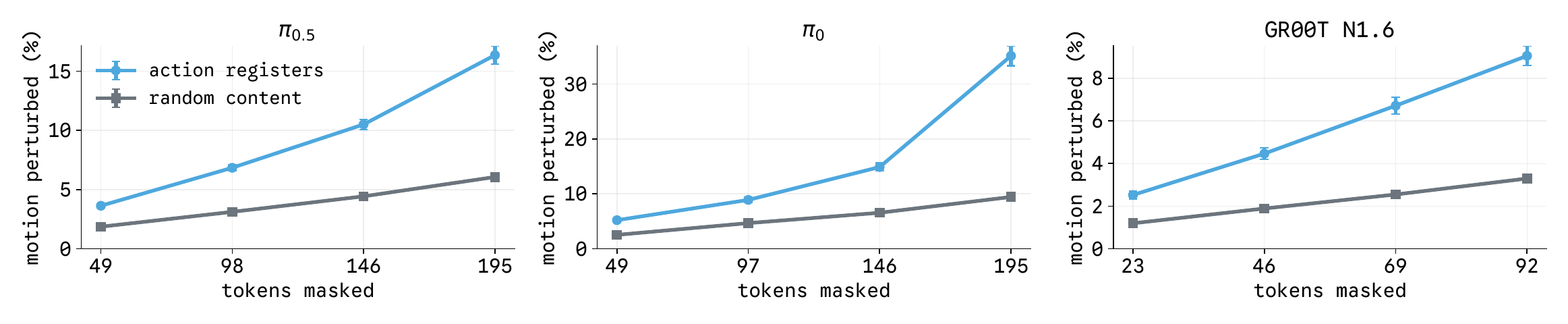}
\caption{\textbf{\rev{Candidate} action registers affect planned motion more than an equal number of content tokens.}
We mask attention from action queries to equal numbers of randomly sampled \rev{candidate action} register (blue) or content (gray) tokens. Trajectory changes are normalized by the magnitude of the original planned motion. Variation reflects repeated sampling at each subset size. \rev{This analysis uses a larger set of tasks than~\cref{fig:motion_perturbed}, whose effect varies widely across tasks, so the two magnitudes are not directly comparable. Here we compare register and content tokens at equal counts.}}
\label{fig:ablation_masked_tokens}
\end{figure}

\textbf{Controlling for the number of masked tokens.}
The register set $\mathcal{R}$ and content set $\mathcal{C}$ defined in~\cref{sec:identifying_registers} contain different numbers of tokens. To control for set size, we mask equal numbers of tokens randomly sampled from \rev{the candidate action registers, which are larger than} $\mathcal{R}$\rev{, and from} $\mathcal{C}$. Across tested subset sizes and policies, masking register tokens consistently perturbs predicted motion more than masking the same number of content tokens (\cref{fig:ablation_masked_tokens}).

\begin{figure}[ht!]
\centering
\includegraphics[width=\linewidth]{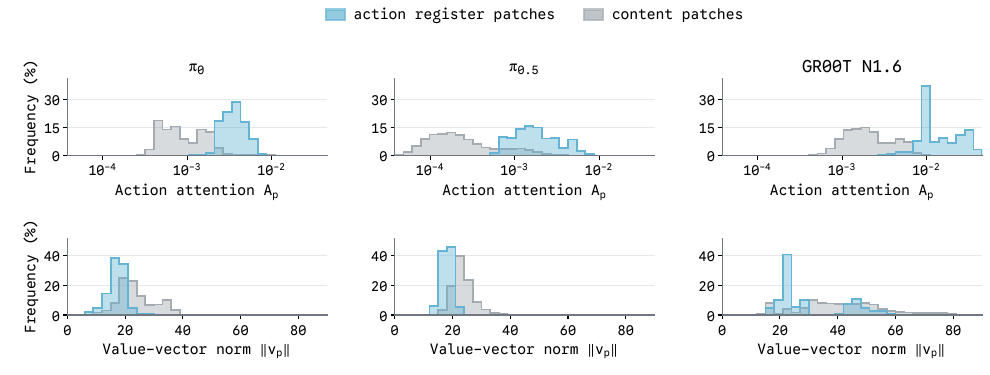}
\caption{\textbf{Action registers are characterized by high attention, not large value-vector norms.}
\emph{Top:} Distribution of action-to-image attention $A_p$ over \rev{candidate action} register (blue) and content (gray) patches\rev{, as in~\cref{tab:reg-norms}}. Across all three policies, high attention concentrates on register tokens. $\pi_0$ and $\pi_{0.5}$ share a PaliGemma/SigLIP backbone and padding layout and exhibit similar distributions, whereas GR00T N1.6 uses a different backbone and concentrates attention on a smaller register set. \emph{Bottom:} Value-vector norms $\|v_p\|$ for the same patches. Unlike classical ViT registers~\citep{darcet2024registers}, \rev{candidate} action registers do not exhibit unusually large norms: their norms are $0.62\times$--$0.87\times$ those of content tokens despite receiving $2.21\times$--$7.86\times$ more attention. We therefore identify action registers through attention concentration rather than feature magnitude.}
\label{fig:register_attention_norms}
\end{figure}

\textbf{Attention versus value-vector norm.}
\rev{The candidate action registers, which contain all registers $\mathcal{R}$ except one GR00T site,} receive $2.21\times$--$7.86\times$ more attention than content tokens, despite their value-vector norms being only $0.62\times$--$0.87\times$ as large (\cref{tab:reg-norms,fig:register_attention_norms}). Their high attention therefore cannot be attributed to unusually large value vectors.

\begin{table}[ht!]
\centering
\small
\caption{\textbf{High \rev{candidate} action-register attention is not explained by larger value vectors.} Ratios between \rev{candidate} action registers and content tokens for action attention and value-vector norm.}
\label{tab:reg-norms}
\begin{tabular}{rccc}
\toprule
Policy & Attention & Value norm & Top-$1\%$ \rev{candidate} registers \\
\midrule
$\pi_{0.5}$-DROID & 2.48$\times$ & 0.87$\times$ & 99.7\% \\
$\pi_0$-DROID & 2.21$\times$ & 0.77$\times$ & 43.2\% \\
GR00T N1.6 & \textbf{7.86$\times$} & 0.62$\times$ & 100.0\% \\
\bottomrule
\end{tabular}
\end{table}

\begin{revision}
\textbf{Register-site controls.}\label{sec:register_controls}
We test whether steering strength comes from the register sites or from padding and background tokens in general. For this, we use a single-chunk probe that applies one gradient update on an empty table ($\pi_{0.5}$, 6 directions $\times$ 6 arm poses $\times$ 3 noise seeds).

\Cref{tab:register_controls} compares a residual on the register sites with a residual on the full region and on the same number of random tokens. In $\pi_{0.5}$, the 35 register sites make up only $18\%$ of the padding but keep $87\%$ of its steering gain, against $40\%$ for the same number of random padding tokens. GR00T N1.6 shows the same pattern.

\begin{table}[H]
\revisioncolor
\centering
\caption{\rev{\textbf{Register sites keep most of the steering gain.} Single-chunk probe. Gain is relative to a residual on the full region, which is all padding for $\pi_{0.5}$ and the background edges and corners that contain the registers for GR00T N1.6. This GR00T region differs from the one-token frame of the candidate action registers.}}
\label{tab:register_controls}
\small
\begin{tabular}{@{}rlc@{}}
\toprule
Policy & Residual on & Gain (\% of full region) \\
\midrule
$\pi_{0.5}$ & All padding (196) & 100 \\
 & \cellcolor{cyan!15}Register sites (35) & \cellcolor{cyan!15}87 \\
 & Random padding (35) & 40 \\
 & Random content (35) & 36 \\
\midrule
GR00T N1.6 & Background-edge region & 100 \\
 & \cellcolor{cyan!15}Register sites (20) & \cellcolor{cyan!15}91 \\
 & Random background (20) & 57 \\
\bottomrule
\end{tabular}
\end{table}

\textbf{The steering strength of the registers therefore does not come from blank tokens.} Appended tokens can also be written freely, yet they steer inconsistently (\cref{tab:channels}). In \myttt{paligemma\_diffusion}, which has the same padding as $\pi_{0.5}$ but no registers, padding even steers less than content (\cref{tab:padding_vs_content}), with lower alignment ($0.72$ vs.\ $0.86$).

\textbf{Action registers versus attention sinks.}\label{sec:register_sinks}
Attention sinks draw attention from all queries and come with massive activations~\citep{xiao2024efficient,sun2024massive}. Action registers behave differently (\cref{tab:register_sinks}). Their hidden-state norms stay close to those of content tokens, and mainly action queries attend to them.

We also take the three tokens of $\pi_{0.5}$ that receive the most attention from all queries as its sinks. They are the first image token, a wrist-view corner, and the first text token, and only one of them is a register site. A residual on these three sinks steers much less than one on three random register sites (\cref{tab:register_sinks}, bottom). \textbf{Action registers therefore mainly serve the action tokens and are not ordinary attention sinks.}

\begin{table}[H]
\revisioncolor
\centering
\caption{\rev{\textbf{Action registers differ from attention sinks.} \emph{Top:} ratios of \rev{candidate} action registers to content tokens over $\pi_0$, $\pi_{0.5}$, and GR00T N1.6, compared with the typical behavior of sinks~\citep{xiao2024efficient,sun2024massive}. Value-norm and action-attention ratios repeat~\cref{tab:reg-norms} and are computed over the candidate action registers. \emph{Bottom:} steering alignment of a residual on three tokens of $\pi_{0.5}$, using the probe of~\cref{tab:register_controls}.}}
\label{tab:register_sinks}
\small
\begin{tabular}{@{}rcc@{}}
\toprule
Ratio to content tokens & Attention sinks (typical) & Candidate action registers \\
\midrule
Value-vector norm & small & $0.62$--$0.87\times$ \\
Hidden-state norm & massive & $0.7$--$1.4\times$ \\
Attention from action queries & high & $\mathbf{2.21}$--$\mathbf{7.86\times}$ \\
Attention from text and image queries & high & $0.9$--$1.2\times$ \\
\bottomrule
\end{tabular}

\vspace{2mm}
\begin{tabular}{@{}rc@{}}
\toprule
Residual on three tokens of $\pi_{0.5}$ & Alignment \\
\midrule
Attention sinks & 0.19 \\
Random register sites & 0.47 \\
\bottomrule
\end{tabular}
\end{table}
\end{revision}

\FloatBarrier

\clearpage
\subsubsection{Runtime analysis}
\label{sec:registeer_runtime}

\textbf{All \rev{simulation experiments and the online robot variant} use the single-gradient (\myttt{grad}) version of \myttt{RegiSteer}.} \rev{Only the slowing-down objective discussed in~\cref{sec:steering_objectives} needs several updates. The pre-computed robot residuals use the iterative \myttt{opt} version, run offline (\cref{eq:realworld-steering}).} We compare \rev{the runtime of \myttt{grad}} with the base policy and iterative optimization (\myttt{opt}, $K$ updates). Measurements use shared H200 GPUs, batch size one, and four flow steps. We time the complete model computation, including steering, after warmup; input preparation and robot/simulator communication are excluded.

\begin{table}[H]
\centering
\small
\caption{\textbf{Single-gradient steering is substantially faster than iterative optimization.} Model latency in milliseconds, reported as median [25th, 75th percentile] over 15 synchronized queries across three scenes per method and model. \rev{Flow Control, DynaGuide, and FRS are timed with the same protocol. \emph{Bottom:} objects placed per episode by $\pi_{0.5}$ on a set of RoboLab tasks separate from those of~\cref{tab:noise_robustness}, with noisy waypoints and the simulator clock running during inference. Bold marks the best steering method.}}
\label{tab:registeer_runtime}
\begin{tabular}{rcc}
\toprule
Method & $\pi_0$ (ms) & $\pi_{0.5}$ (ms) \\
\midrule
Base & 54 [53, 55] & 57 [54, 58] \\
\rev{Flow Control} & \rev{61 [60, 63]} & \rev{65 [64, 66]} \\
\cellcolor{cyan!15}\myttt{RegiSteer} (\myttt{grad}) & \cellcolor{cyan!15}163 [161, 163] & \cellcolor{cyan!15}177 [144, 178] \\
\rev{DynaGuide} & \rev{177 [173, 180]} & \rev{186 [184, 187]} \\
\rev{FRS} & \rev{188 [185, 189]} & \rev{204 [201, 205]} \\
\myttt{RegiSteer} (\myttt{opt}, $K=40$) & 3084 [2936, 3228] & 3379 [3119, 3547] \\
\myttt{RegiSteer} (\myttt{opt}, $K=120$) & 8938 [8840, 9077] & 10009 [9712, 10195] \\
\bottomrule
\end{tabular}

\vspace{2mm}
\rev{\begin{tabular}{rcc}
\toprule
Clock running, objects placed & $\sigma=8$\,cm & $\sigma=16$\,cm \\
\midrule
Base & 0.37 & 0.37 \\
Flow Control & 0.60 & 0.50 \\
IK-EE & 0.50 & 0.43 \\
\cellcolor{cyan!15}\myttt{RegiSteer} (\myttt{grad}) & \cellcolor{cyan!15}\textbf{1.07} & \cellcolor{cyan!15}\textbf{0.80} \\
\bottomrule
\end{tabular}}
\end{table}

\myttt{grad} takes 163--177\,ms per action chunk, about $3\times$ the base policy, whereas \myttt{opt} takes 3--10\,s. \rev{\myttt{grad} is slower than Flow Control but faster than FRS. When the simulator clock keeps running during inference, \myttt{RegiSteer} places the most objects at both noise levels (\cref{tab:registeer_runtime}, bottom)}. The real-world demonstrations reuse offline residuals, adding only approximately $0.1\%$ inference overhead (\cref{sec:realworld_details}).

\subsection{Which policies develop action registers, and why?}
\label{sec:which-policies}

Action registers are not determined by architecture or image geometry alone. Policies with nearly identical architectures can differ in whether registers emerge, while policies with different backbones can both develop them, suggesting that training also plays an important role.

We first compare $\pi_0$, $\pi_{0.5}$, and \myttt{paligemma\_diffusion} on DROID~\citep{beyer2024paligemma,black2025pi0,physicalintelligence2025pi05,atreya2025roboarena,khazatsky2024droid}. All three use a PaliGemma/SigLIP backbone with the same image preprocessing~\citep{zhai2023siglip}, yielding 256 image patches, including 98 fixed padding patches. To measure whether attention concentrates on these padding locations, we compute the ratio of mean attention to padding tokens over mean attention to content tokens. This border/content ratio is $2.81$ for $\pi_{0.5}$ and $2.35$ for $\pi_0$, but only $0.54$ for \myttt{paligemma\_diffusion} (\cref{tab:reg-same-arch}). Thus, sharing the same backbone and padding geometry is insufficient for action registers to emerge. \rev{Steering shows the same split. A residual on the padding of \myttt{paligemma\_diffusion} gives $0.70\times$ the gain of a residual on the same number of random content tokens, whereas in $\pi_{0.5}$ padding gives $1.71\times$ the gain of content (\cref{tab:padding_vs_content}). Padding is therefore not special in itself, and it becomes the strongest channel only when registers form.}

\begin{table}[ht!]
\centering
\small
\caption{\textbf{Shared architecture and padding do not ensure register formation.} Related PaliGemma-based policies differ substantially in their attention to padding tokens on the same DROID observation.}
\label{tab:reg-same-arch}
\begin{tabular}{rcc}
\toprule
Policy & Border/content & Action registers? \\
\midrule
$\pi_{0.5}$-DROID & \textbf{2.81}$\times$ & yes \\
$\pi_0$-DROID & 2.35$\times$ & yes \\
\myttt{paligemma\_diffusion} & 0.54$\times$ & no \\
\bottomrule
\end{tabular}
\end{table}

\begin{table}[H]
\revisioncolor
\centering
\caption{\rev{\textbf{Padding is the strongest channel only when registers form.} Gain of a residual on all padding tokens relative to one on the same number of random content tokens.}}
\label{tab:padding_vs_content}
\small
\begin{tabular}{@{}rcc@{}}
\toprule
Policy & Action registers & Gain, padding / content \\
\midrule
$\pi_{0.5}$ & yes & $1.71\times$ \\
\myttt{paligemma\_diffusion} & no & $0.70\times$ \\
\bottomrule
\end{tabular}
\end{table}

Conversely, action registers are not specific to the PaliGemma family. GR00T N1.6~\citep{nvidia2025grootn16}, which uses a different backbone and action head, develops registers at fixed image corners. These \rev{candidate} register tokens receive $7.86\times$ more attention than content tokens and account for all of the top-$1\%$ most-attended image tokens (\cref{tab:reg-norms,fig:register_attention_norms}).

Together, these observations suggest that register formation depends on factors beyond architecture and image geometry, potentially including the training procedure. Establishing which factors cause registers to emerge would require controlled training runs and analysis across intermediate checkpoints, which we leave to future work.

\FloatBarrier

\begin{minipage}{\linewidth}
\subsection{Linear probing on canonical axes}
\label{sec:linear_probe}

\begin{wrapfigure}{r}{0.4\linewidth}
\centering
\includegraphics[width=\linewidth]{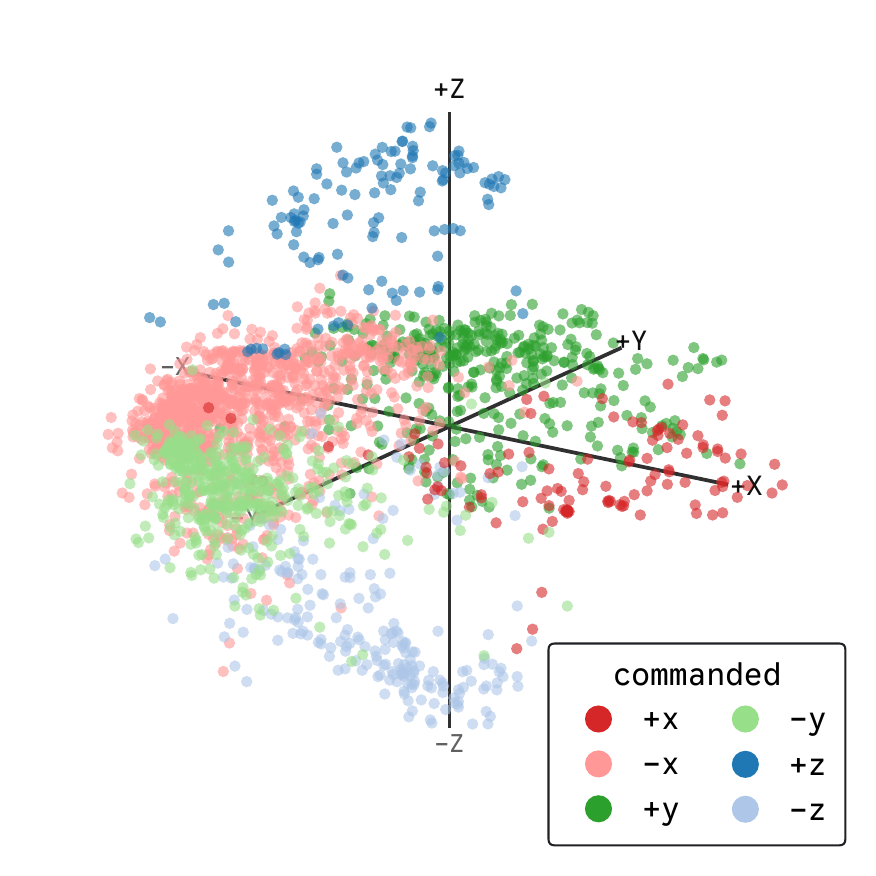}
\caption{{Illustration of directional probing of register residuals.} }
\label{fig:linear-probe}
\end{wrapfigure}

We test whether a linear probe can recover the commanded direction from the register residual $\boldsymbol{\delta}$. During $\pi_{0.5}$ rollouts on nine RoboLab tasks we log the steering solution at every online re-solve, giving $2264$ records, each pairing a commanded unit end-effector direction $\boldsymbol{u}\in\mathbb{R}^{3}$ with its optimized residual $\boldsymbol{\delta}\in\mathbb{R}^{4096}$. Per task, we center the residuals and project them onto their top $r$ principal components, $\boldsymbol{c}=\boldsymbol{W}^{\top}(\boldsymbol{\delta}-\bar{\boldsymbol{\delta}})$, then fit a linear probe
\begin{equation}
  \hat{\boldsymbol{u}} = \boldsymbol{A}_{\mathrm{task}}\,\boldsymbol{c}, \qquad \boldsymbol{A}_{\mathrm{task}}\in\mathbb{R}^{3\times r},
  \label{eq:linear-probe}
\end{equation}
whose three outputs estimate the world-frame $x$, $y$, and $z$ components of the commanded displacement. We pool the per-task predictions in their shared world frame and color points by the dominant commanded axis. Under $5$-fold cross-validation, the directional separation in \cref{fig:linear-probe} indicates that the commanded axis is linearly decodable from the residual. We also observe a bias towards $-x$ direction because $\pi_{0.5}$ has an implicit bias of moving towards the table.
\end{minipage}

\FloatBarrier

\subsection{Waypoint assignment}
\label{sec:waypoint_assignment}

Here we detail how we construct the sparse waypoint sequence $\{\vp_j^\star\}$ used to define the steering direction $d_t^\star$ in~\cref{eq:desired-direction}. Waypoints are generated once at the start of each task and remain fixed throughout the rollout.

\begin{figure}[H]
\centering
\includegraphics[width=0.9\linewidth]{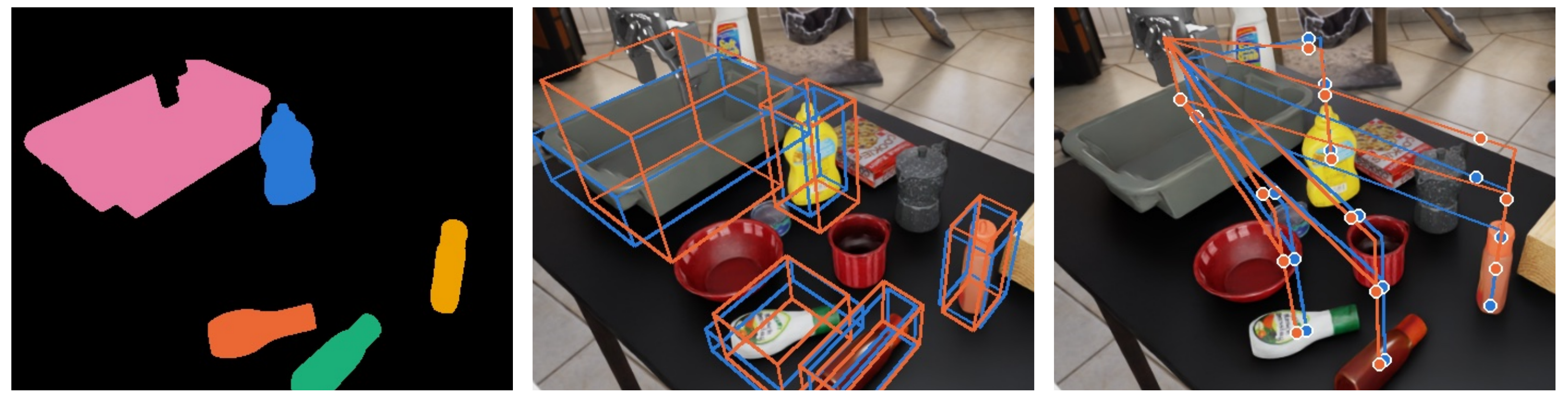}
\caption{\textbf{Calibrated silhouettes provide coarse spatial guidance without specifying grasp points.} Waypoint-generation pipeline. Orange shows 3D bounding boxes and waypoints estimated from calibrated multi-view observations; blue shows their counterparts obtained from simulator ground-truth geometry.}
\label{fig:waypoint}
\end{figure}

We first identify the objects relevant to the task. In RoboLab, these objects are specified by the task definition, although they could also be proposed by a higher-level vision-language agent, as in~\cite{gemini2026robotics_er15}. For each object, we obtain a binary mask in every calibrated camera view. These masks can be generated using a text-grounded segmentation model; for our large-scale RoboLab experiments, we instead use simulator-provided {2D masks}~\citep{mittal2025isaaclab}. \rev{On the seven tasks of~\cref{fig:robolab_astra}, we also test masks from Grounded-SAM~2~\citep{ren2024grounded,ravi2025sam2} (\cref{tab:planner}).} From these 2D masks, we estimate object geometry using only calibrated multi-view information. We triangulate the mask centroids to initialize the 3D location, construct a local voxel grid, and apply shape-from-silhouette~\citep{laurentini1994visual} by retaining voxels that project inside the corresponding masks across views. The surviving volume defines a coarse 3D bounding box, from which we place offset waypoint anchors and interpolate the sequence $\{\vp_j^\star\}$. These multi-view estimates are shown in orange in~\cref{fig:waypoint}. For reference, blue shows the same construction using simulator 3D geometry.

Importantly, \textbf{we never place waypoints at grasp, contact, or other object-affordance points}. The waypoints guide only free-space approach and transport. After the waypoint near the object is reached, steering is disabled and the VLA determines the grasp, release, orientation, and whole-arm motion from its learned visual and manipulation priors.

\FloatBarrier

\subsection{Real-world deployment}
\label{sec:realworld_details}

We deploy \myttt{RegiSteer} on an SO-101 arm with MolmoAct2~\citep{fang2026molmoact2}, two RGB cameras, and remote inference on an H200. Registers are identified once, as in simulation. Here we pre-compute six residuals $\{\delta_u\}$, one per Cartesian direction $u\in\{\pm\hat{x},\pm\hat{y},\pm\hat{z}\}$ from our empty table setup, instead of optimizing at each policy query.

Specifically, each residual $\delta_u$ is optimized to shift the predicted end-effector (EE) endpoint by $d=100$\,mm along direction $u$:
\begin{equation}
    \delta_u
    =
    \arg\min_{\delta}
    \left\|
        \big(\vp_T(\delta)-\vp_T(0)\big)-du
    \right\|^2
    +
    \lambda\|\delta\|^2.
    \label{eq:realworld-steering}
\end{equation}
Here, $\vp_T(\delta)$ is the predicted EE endpoint, computed with differentiable FK, and $\lambda=0.1$. We use identical flow-sampling noise for $\vp_T(\delta)$ and $\vp_T(0)$ to isolate the residual's effect. At deployment, we add the residual for the desired direction to the registers, with no online optimization or weight updates. This adds approximately $0.1\%$ inference overhead, excluding remote communication. Across five held-out scenes, the six residuals achieve mean directional alignment of $0.987$ (at least $0.96$ per direction) and $50$--$95$\,mm EE displacement (\cref{tab:ee-directions}).

\begin{table}[ht!]
\centering
\caption{\textbf{Directional steering with pre-computed \rev{and online} residuals.}
Results across six Cartesian directions and five held-out scenes\rev{. Min.\ alignment is taken over directions, and EE displacement is per query}.}
\label{tab:ee-directions}
\small
\setlength{\tabcolsep}{3pt}
\begin{tabular}{rccccc}
\toprule
\rev{Variant} & Directions & Scenes & Mean alignment & Min. alignment & EE displacement \\
\midrule
\rev{Pre-computed (offline)} & $6$ & $5$ & $0.987$ & $\geq 0.96$ & $50$--$95$\,mm \\
\rev{Online (gradient at every query)} & \rev{$6$} & \rev{$5$} & \rev{$0.995$} & \rev{$\geq 0.98$} & \rev{$10$--$25$\,mm} \\
\bottomrule
\end{tabular}
\end{table}

\rev{\paragraph{Online steering on the robot.}
The online gradient variant also steers the robot (\cref{tab:ee-directions}). It is more accurate because it recomputes the residual for the current scene and arm pose, but it moves less per query because it takes one fixed-size step (\cref{eq:steering-grad}) instead of optimizing toward a $100$\,mm displacement (\cref{eq:realworld-steering}). Over five trials per task, both variants raise task success well above MolmoAct2 alone, from 1/5 and 0/5 to 4/5 and 3/5 with pre-computed residuals and to 5/5 and 4/5 online (\cref{tab:ee-success}). For the online variant, we set the waypoints ourselves relative to the end-effector position. Each online query also waits for the gradient on the remote GPU, so the demonstrations of~\cref{fig:realworld} use pre-computed residuals.}

\begin{table}[ht!]
\revisioncolor
\centering
\caption{\rev{\textbf{Task success with pre-computed and online residuals.} Five trials per task. For the online variant, we set the waypoints ourselves relative to the end-effector position.}}
\label{tab:ee-success}
\small
\setlength{\tabcolsep}{3pt}
\begin{tabular}{rccc}
\toprule
Task success & MolmoAct2 & + pre-computed & + online \\
\midrule
Pick the leftmost object and drop it into the bin & 1/5 & 4/5 & \textbf{5/5} \\
White object into the mug, black object into the bin & 0/5 & 3/5 & \textbf{4/5} \\
\bottomrule
\end{tabular}
\end{table}

\begin{figure}[p]
\revisioncolor
\centering
\includegraphics[width=0.52\linewidth]{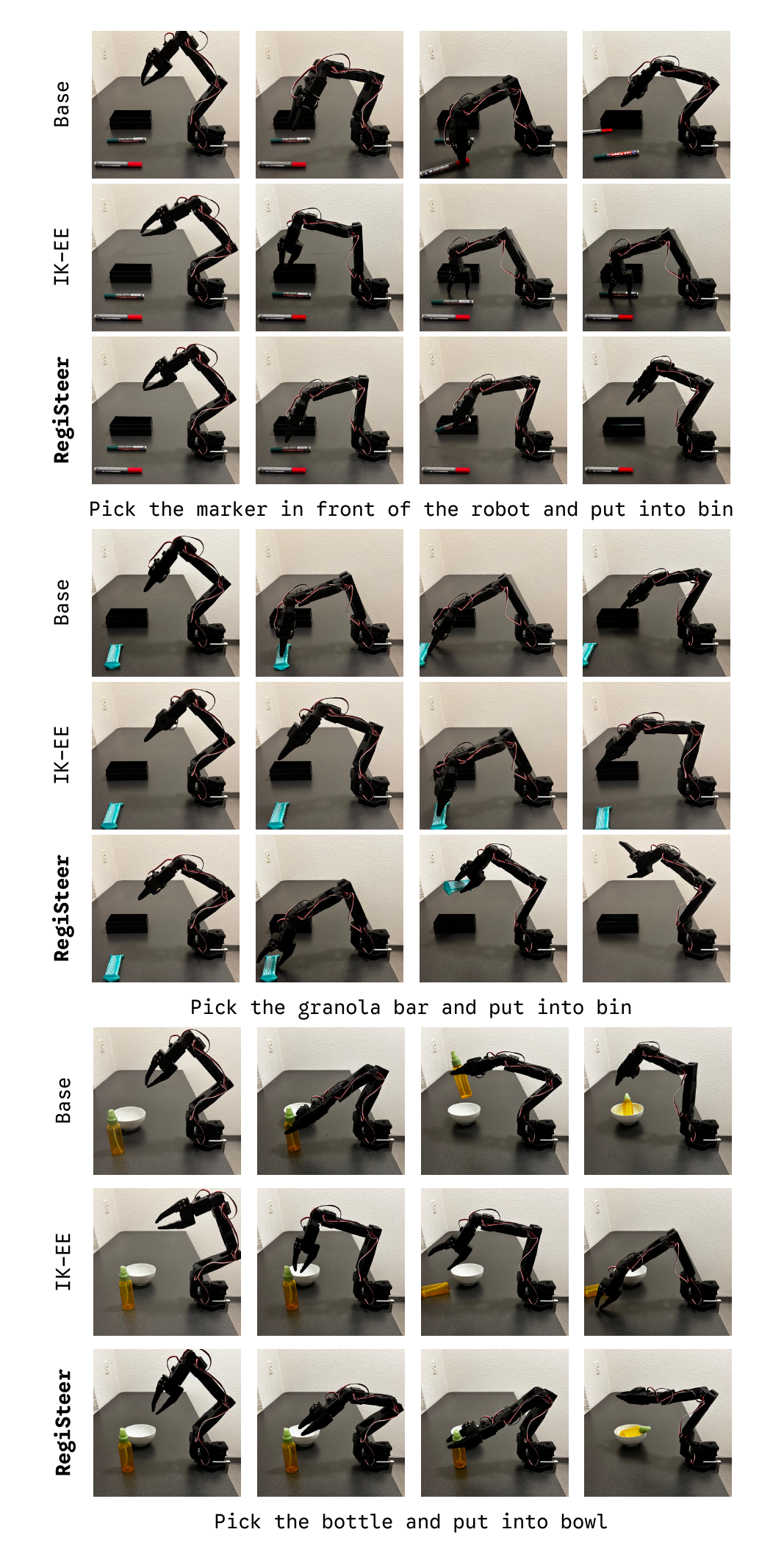}
\caption{\rev{\textbf{Real-robot rollouts of MolmoAct2 alone (Base), IK-EE, and \myttt{RegiSteer}.} Four frames from one rollout of each method. IK-EE keeps its initial wrist orientation and does not grasp the marker or the granola bar, and it knocks the bottle over. The base policy picks the wrong marker, and on the granola bar task it moves over the bin without holding the bar.}}
\label{fig:robot_rollouts}
\end{figure}

\begin{figure}[p]
\revisioncolor
\centering
\includegraphics[width=0.475\linewidth]{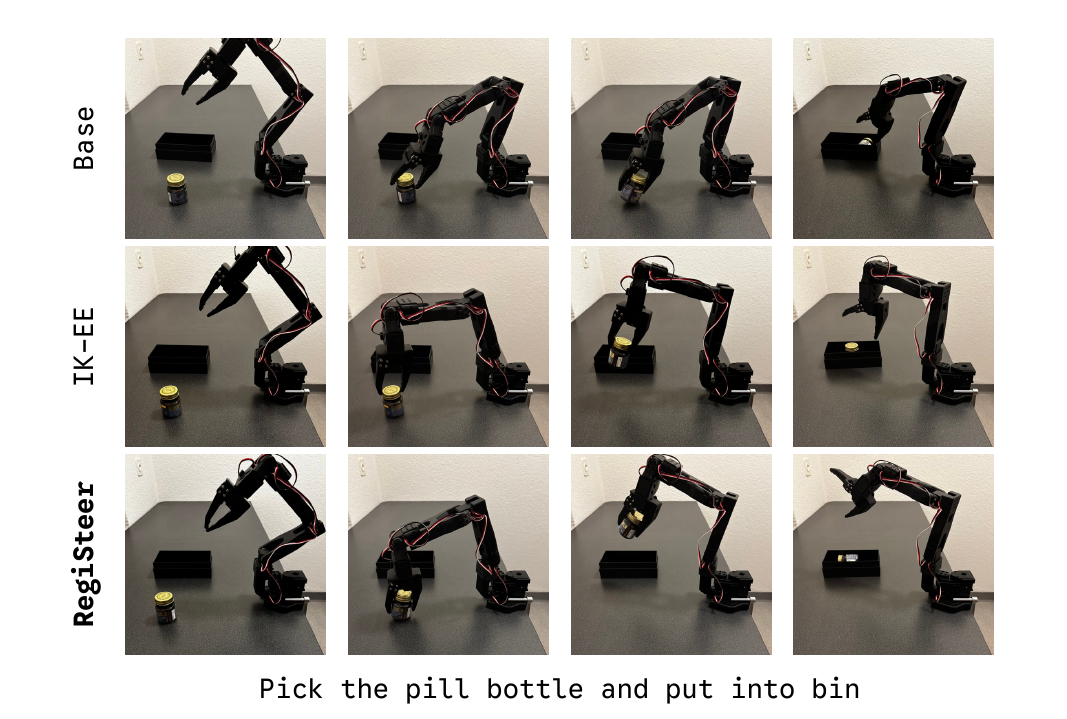}
\caption{\rev{\textbf{Real-robot rollouts on the pill bottle task.} Four frames from one rollout of each method. The upright pill bottle is easy to grasp from above at any wrist angle, so the initial wrist orientation that IK-EE keeps already suits the grasp, and IK-EE succeeds in all five trials.}}
\label{fig:robot_rollouts_pill}
\end{figure}

\begin{revision}
\paragraph{Comparison with IK-EE on the robot.}
We add four pick-and-place tasks and run five trials per task for MolmoAct2 alone, IK-EE, and the online variant of \myttt{RegiSteer} (\cref{tab:ik-ee-robot}). As before, we follow the MolmoAct2 Hugging Face repository and use two external RGB cameras. For each object, we set one waypoint manually, 3\,cm from the object, and another 5\,cm above the drop-off point. Both steering methods use these same waypoints. IK-EE moves the arm to each waypoint with IK and then hands control to MolmoAct2. On the way, IK-EE keeps its initial wrist orientation, and MolmoAct2 cannot recover from this state after the handoff. With \myttt{RegiSteer}, MolmoAct2 still generates every action, and it rotates the wrist as the arm approaches the object. Over the 20 trials, \myttt{RegiSteer} succeeds in 15, MolmoAct2 alone in 8, and IK-EE in 5. \myttt{RegiSteer} matches or exceeds both on every task, and \textbf{its gain over IK-EE is significant} ($p=0.004$, two-sided Fisher exact test). IK-EE succeeds only on the pill bottle task. This upright object is easy to grasp from above at any wrist angle, so the initial wrist orientation that IK-EE keeps already suits the grasp. \cref{fig:robot_rollouts,fig:robot_rollouts_pill} show one trial of each method per task.
\end{revision}

\begin{table}[ht!]
\revisioncolor
\centering
\caption{\rev{\textbf{\myttt{RegiSteer} outperforms IK-EE on the real robot.} Task success over five trials per task. IK-EE and \myttt{RegiSteer} (online variant) use the same waypoints, set manually 3\,cm from the object and 5\,cm above the drop-off point.}}
\label{tab:ik-ee-robot}
\small
\setlength{\tabcolsep}{3pt}
\begin{tabular}{rccc}
\toprule
Task success & MolmoAct2 & + IK-EE & \cellcolor{cyan!15}+ \myttt{RegiSteer} \\
\midrule
Pick the marker in front of the robot and put into bin & 0/5 & 0/5 & \cellcolor{cyan!15}\textbf{2/5} \\
Pick the granola bar and put into bin & 2/5 & 0/5 & \cellcolor{cyan!15}\textbf{4/5} \\
Pick the bottle and put into bowl & 3/5 & 0/5 & \cellcolor{cyan!15}\textbf{4/5} \\
Pick the pill bottle and put into bin & 3/5 & \textbf{5/5} & \cellcolor{cyan!15}\textbf{5/5} \\
\midrule
Total & 8/20 & 5/20 & \cellcolor{cyan!15}\textbf{15/20} \\
\bottomrule
\end{tabular}
\end{table}

\FloatBarrier

\subsection{RoboLab quantitative results}
\label{sec:robolab_detailed}

\cref{tab:robolab_detailed} breaks down the 120-task evaluation by difficulty and competency, using the same seeds across steering methods.
\begin{table}[ht!]
\caption{\textbf{Register steering improves object placement over each base policy in every reported category.} Scores on the 120-task RoboLab~\citep{yang2026robolab} suite. OBJ\% is the percentage of objects correctly picked and placed; SR\% is the percentage of completed tasks, which may require multiple placements. We evaluate six seeds per task, shared across methods. Difficulty and competency columns group the same task suite.}
\label{tab:robolab_detailed}
\tiny
\centering
\setlength{\tabcolsep}{1.1pt}
\begin{tabular}{rl|cc|cc|cc|cc|cc|cc}
\toprule
& &
\multicolumn{6}{c|}{RoboLab (Difficulty, 120 tasks)} &
\multicolumn{6}{c}{RoboLab (Competency, 120 tasks)} \\

& &
\multicolumn{2}{c|}{Simple} &
\multicolumn{2}{c|}{Moderate} &
\multicolumn{2}{c|}{Complex} &
\multicolumn{2}{c|}{Visual} &
\multicolumn{2}{c|}{Relational} &
\multicolumn{2}{c}{Procedural} \\
\cline{3-14}

Model & Method
& OBJ\% & SR\%
& OBJ\% & SR\%
& OBJ\% & SR\%
& OBJ\% & SR\%
& OBJ\% & SR\%
& OBJ\% & SR\% \\
\hline

\multirow{5}{*}{$\pi_{0.5}$}
& Base
& 16.6\,{\tiny$\pm$2.1} & 10.9\,{\tiny$\pm$2.0}
& 18.7\,{\tiny$\pm$5.2} & 8.0\,{\tiny$\pm$2.1}
& 27.0\,{\tiny$\pm$4.8} & 2.2\,{\tiny$\pm$2.1}
& 19.5\,{\tiny$\pm$3.4} & 9.5\,{\tiny$\pm$0.2}
& 15.8\,{\tiny$\pm$3.5} & 3.4\,{\tiny$\pm$1.5}
& 25.5\,{\tiny$\pm$9.2} & 3.1\,{\tiny$\pm$2.5} \\
& +FRS
& 14.9\,{\tiny$\pm$3.3} & 12.9\,{\tiny$\pm$3.1}
& 22.6\,{\tiny$\pm$4.8} & 13.8\,{\tiny$\pm$4.4}
& 25.2\,{\tiny$\pm$2.3} & 3.6\,{\tiny$\pm$3.1}
& 20.3\,{\tiny$\pm$3.3} & 12.7\,{\tiny$\pm$3.3}
& 15.5\,{\tiny$\pm$1.9} & 7.7\,{\tiny$\pm$1.5}
& 24.6\,{\tiny$\pm$2.0} & 7.3\,{\tiny$\pm$1.8} \\
& +Flow Control
& 13.0\,{\tiny$\pm$2.5} & 10.0\,{\tiny$\pm$1.8}
& 17.7\,{\tiny$\pm$1.5} & 9.1\,{\tiny$\pm$4.5}
& 28.4\,{\tiny$\pm$3.4} & 9.5\,{\tiny$\pm$7.2}
& 19.8\,{\tiny$\pm$2.0} & 10.8\,{\tiny$\pm$2.5}
& 12.2\,{\tiny$\pm$3.1} & 4.7\,{\tiny$\pm$1.4}
& 26.9\,{\tiny$\pm$4.5} & 9.7\,{\tiny$\pm$6.8} \\
& +IK-EE
& 15.5\,{\tiny$\pm$1.9} & 11.1\,{\tiny$\pm$1.8}
& 18.7\,{\tiny$\pm$3.8} & 8.8\,{\tiny$\pm$7.0}
& 32.4\,{\tiny$\pm$7.1} & 4.9\,{\tiny$\pm$4.3}
& 22.1\,{\tiny$\pm$4.5} & 9.3\,{\tiny$\pm$4.0}
& 14.1\,{\tiny$\pm$4.0} & 3.6\,{\tiny$\pm$1.6}
& 24.4\,{\tiny$\pm$7.9} & 5.9\,{\tiny$\pm$5.1} \\
& \cellcolor{cyan!15}+\myttt{RegiSteer}
& \cellcolor{cyan!15}{20.4}\,{\tiny$\pm$1.2} & \cellcolor{cyan!15}{15.7}\,{\tiny$\pm$3.1}
& \cellcolor{cyan!15}{25.1}\,{\tiny$\pm$4.9} & \cellcolor{cyan!15}{11.5}\,{\tiny$\pm$6.5}
& \cellcolor{cyan!15}{32.9}\,{\tiny$\pm$1.6} & \cellcolor{cyan!15}{7.1}\,{\tiny$\pm$7.1}
& \cellcolor{cyan!15}{24.4}\,{\tiny$\pm$2.1} & \cellcolor{cyan!15}{13.3}\,{\tiny$\pm$3.8}
& \cellcolor{cyan!15}{21.7}\,{\tiny$\pm$2.1} & \cellcolor{cyan!15}{6.5}\,{\tiny$\pm$1.4}
& \cellcolor{cyan!15}{30.5}\,{\tiny$\pm$2.2} & \cellcolor{cyan!15}{6.9}\,{\tiny$\pm$2.4} \\
\hline

\multirow{5}{*}{$\pi_0$}
& Base
& 2.4\,{\tiny$\pm$0.7} & 0.0\,{\tiny$\pm$0.0} & 3.1\,{\tiny$\pm$1.5} & 0.0\,{\tiny$\pm$0.0}
& 2.5\,{\tiny$\pm$0.8} & 0.0\,{\tiny$\pm$0.0} & 1.4\,{\tiny$\pm$0.9} & 0.0\,{\tiny$\pm$0.0}
& 1.8\,{\tiny$\pm$1.4} & 0.0\,{\tiny$\pm$0.0} & 1.4\,{\tiny$\pm$0.0} & 0.0\,{\tiny$\pm$0.0} \\
& +FRS
& 3.8\,{\tiny$\pm$0.0} & 2.1\,{\tiny$\pm$0.5}
& 5.9\,{\tiny$\pm$1.9} & 3.1\,{\tiny$\pm$0.0}
& 5.2\,{\tiny$\pm$0.8} & 0.0\,{\tiny$\pm$0.0}
& 4.4\,{\tiny$\pm$0.0} & 1.1\,{\tiny$\pm$0.4}
& 4.6\,{\tiny$\pm$0.3} & 3.7\,{\tiny$\pm$1.2}
& 5.0\,{\tiny$\pm$0.7} & 0.0\,{\tiny$\pm$0.0} \\
& +Flow Control
& 4.3\,{\tiny$\pm$2.2} & 3.6\,{\tiny$\pm$1.8}
& 8.2\,{\tiny$\pm$4.9} & 4.2\,{\tiny$\pm$1.8}
& 12.2\,{\tiny$\pm$2.7} & 0.0\,{\tiny$\pm$0.0}
& 6.7\,{\tiny$\pm$0.7} & 3.8\,{\tiny$\pm$1.3}
& 7.2\,{\tiny$\pm$2.4} & 4.1\,{\tiny$\pm$2.8}
& 13.3\,{\tiny$\pm$0.8} & 0.0\,{\tiny$\pm$0.0} \\
& +IK-EE
& 5.4\,{\tiny$\pm$1.9} & {5.7}\,{\tiny$\pm$1.8}
& 6.2\,{\tiny$\pm$3.1} & 1.8\,{\tiny$\pm$1.0}
& 9.5\,{\tiny$\pm$2.3} & 0.0\,{\tiny$\pm$0.0}
& 5.9\,{\tiny$\pm$1.8} & {2.1}\,{\tiny$\pm$0.7}
& 6.0\,{\tiny$\pm$0.0} & 4.9\,{\tiny$\pm$0.0}
& 9.5\,{\tiny$\pm$2.2} & 0.0\,{\tiny$\pm$0.0}
\\
& \cellcolor{cyan!15}+\myttt{RegiSteer}
& \cellcolor{cyan!15}{12.0}\,{\tiny$\pm$0.1} & \cellcolor{cyan!15}4.7\,{\tiny$\pm$0.0} & \cellcolor{cyan!15}{14.9}\,{\tiny$\pm$3.2} & \cellcolor{cyan!15}{10.4}\,{\tiny$\pm$1.8}
& \cellcolor{cyan!15}{12.2}\,{\tiny$\pm$1.4} & \cellcolor{cyan!15}0.0\,{\tiny$\pm$0.0} & \cellcolor{cyan!15}{10.0}\,{\tiny$\pm$0.0} & \cellcolor{cyan!15}1.3\,{\tiny$\pm$0.0}
& \cellcolor{cyan!15}{16.1}\,{\tiny$\pm$1.4} & \cellcolor{cyan!15}{13.0}\,{\tiny$\pm$1.4} & \cellcolor{cyan!15}{14.8}\,{\tiny$\pm$1.6} & \cellcolor{cyan!15}0.0\,{\tiny$\pm$0.0}
\\
\hline

\multirow{5}{*}{GR00TN1.6}
& Base
& 11.6\,{\tiny$\pm$5.1} & 8.3\,{\tiny$\pm$2.4}
& 7.7\,{\tiny$\pm$1.5} & 5.2\,{\tiny$\pm$1.8}
& 7.2\,{\tiny$\pm$3.9} & 0.0\,{\tiny$\pm$0.0}
& 5.7\,{\tiny$\pm$1.9} & 3.4\,{\tiny$\pm$3.0}
& 10.8\,{\tiny$\pm$1.2} & 8.1\,{\tiny$\pm$1.4}
& 9.5\,{\tiny$\pm$5.0} & 0.0\,{\tiny$\pm$0.0} \\
& +FRS
& 7.8\,{\tiny$\pm$1.3} & 7.0\,{\tiny$\pm$1.6}
& 7.7\,{\tiny$\pm$0.8} & 2.1\,{\tiny$\pm$0.9}
& 16.2\,{\tiny$\pm$1.4} & 2.4\,{\tiny$\pm$2.1}
& 9.8\,{\tiny$\pm$1.2} & 5.1\,{\tiny$\pm$1.7}
& 6.4\,{\tiny$\pm$1.8} & 3.3\,{\tiny$\pm$1.9}
& 17.1\,{\tiny$\pm$1.9} & 2.1\,{\tiny$\pm$2.1} \\
& +Flow Control
& 4.3\,{\tiny$\pm$1.9} & 5.2\,{\tiny$\pm$3.6}
& 4.1\,{\tiny$\pm$2.4} & 0.0\,{\tiny$\pm$0.0}
& 6.3\,{\tiny$\pm$2.8} & 0.0\,{\tiny$\pm$0.0}
& 4.7\,{\tiny$\pm$0.6} & 3.0\,{\tiny$\pm$2.0}
& 2.8\,{\tiny$\pm$1.8} & 2.4\,{\tiny$\pm$2.4}
& 8.1\,{\tiny$\pm$3.0} & 0.0\,{\tiny$\pm$0.0} \\
& +IK-EE
& 7.6\,{\tiny$\pm$1.1} & 5.2\,{\tiny$\pm$0.9}
& 8.2\,{\tiny$\pm$3.6} & 3.1\,{\tiny$\pm$3.1}
& 19.4\,{\tiny$\pm$2.1} & 0.0\,{\tiny$\pm$0.0}
& 10.6\,{\tiny$\pm$1.0} & 3.8\,{\tiny$\pm$1.3}
& 5.2\,{\tiny$\pm$2.5} & 1.6\,{\tiny$\pm$1.4}
& 19.0\,{\tiny$\pm$0.8} & 2.4\,{\tiny$\pm$1.4} \\
& \cellcolor{cyan!15}+\myttt{RegiSteer}
& \cellcolor{cyan!15}16.7\,{\tiny$\pm$1.7} & \cellcolor{cyan!15}13.5\,{\tiny$\pm$2.4}
& \cellcolor{cyan!15}13.3\,{\tiny$\pm$3.2} & \cellcolor{cyan!15}5.4\,{\tiny$\pm$3.1}
& \cellcolor{cyan!15}32.0\,{\tiny$\pm$4.1} & \cellcolor{cyan!15}0.0\,{\tiny$\pm$0.0}
& \cellcolor{cyan!15}20.0\,{\tiny$\pm$1.2} & \cellcolor{cyan!15}8.5\,{\tiny$\pm$2.7}
& \cellcolor{cyan!15}12.4\,{\tiny$\pm$0.7} & \cellcolor{cyan!15}7.3\,{\tiny$\pm$4.2}
& \cellcolor{cyan!15}32.4\,{\tiny$\pm$3.0} & \cellcolor{cyan!15}0.0\,{\tiny$\pm$0.0} \\
\bottomrule
\end{tabular}
\end{table}

\FloatBarrier

\clearpage
\subsection{Additional RoboLab qualitative results}
\label{sec:robolab_qualitative}

\begin{figure}[H]
\centering
\includegraphics[width=0.80\linewidth]{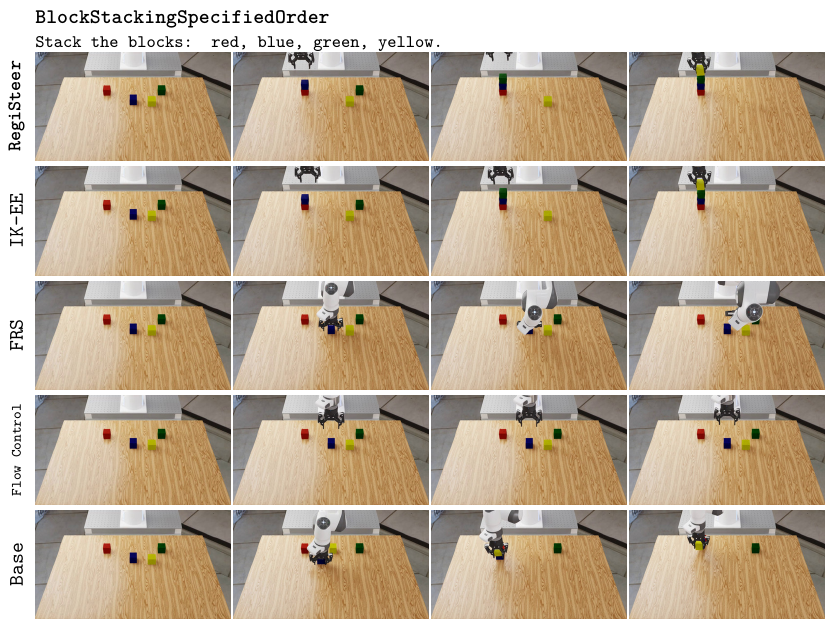}
\caption{\textbf{\myttt{RegiSteer} and \myttt{IK-EE} complete the ordered stack.} \myttt{FRS} reaches the blue block without stacking it; \myttt{Flow Control} hovers above it, and the base policy leaves the stack unfinished.}
\label{fig:robolab_stacking}
\end{figure}

\begin{figure}[H]
\centering
\includegraphics[width=0.80\linewidth]{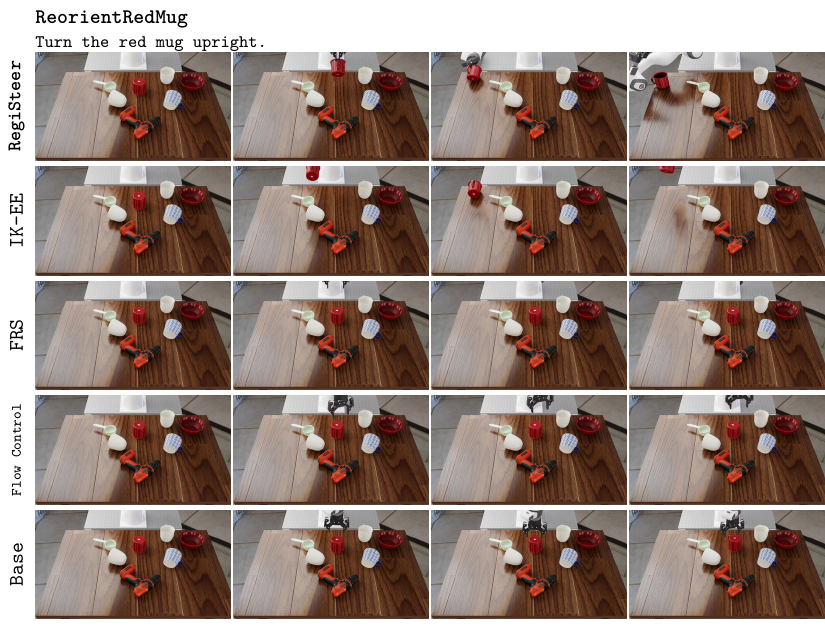}
\caption{\textbf{\myttt{RegiSteer} turns the mug upright.} \myttt{IK-EE} and the base policy leave it inverted; \myttt{FRS} fails to grasp it, while \myttt{Flow Control} stalls above it.}
\label{fig:robolab_mug_reorientation}
\end{figure}

\begin{figure}[H]
\centering
\includegraphics[width=0.82\linewidth]{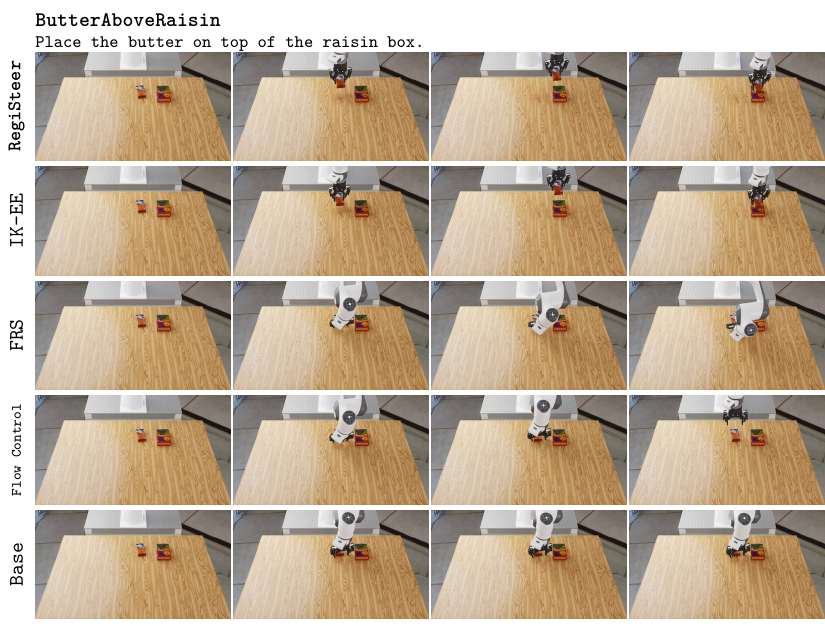}
\caption{\textbf{\myttt{RegiSteer} and \myttt{IK-EE} place the butter on the raisin box.} \myttt{FRS}, \myttt{Flow Control}, and the base policy approach the butter but leave it off the box.}
\label{fig:robolab_relative_placement}
\end{figure}

\begin{figure}[H]
\centering
\includegraphics[width=0.82\linewidth]{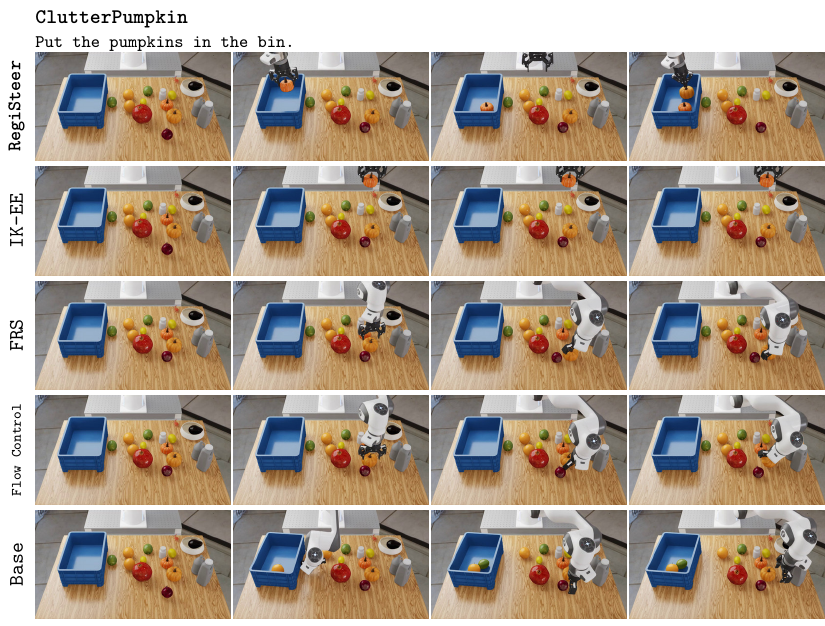}
\caption{\textbf{\myttt{RegiSteer} transfers pumpkins from clutter to the bin.} \myttt{IK-EE} holds a pumpkin away from the bin; \myttt{FRS} and \myttt{Flow Control} stall near the objects, while the base policy picks other fruit.}
\label{fig:robolab_clutter_comparison}
\end{figure}

\begin{figure}[H]
\centering
\includegraphics[width=0.82\linewidth]{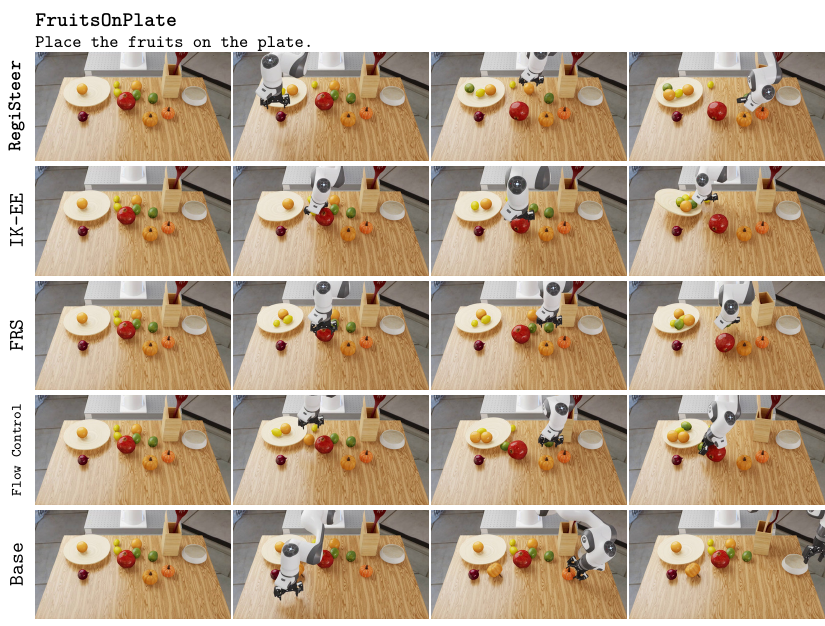}
\caption{\textbf{All four steering methods transfer fruit to the plate.} \myttt{RegiSteer}, \myttt{IK-EE}, \myttt{FRS}, and \myttt{Flow Control} make repeated transfers, while the base policy handles distractor objects.}
\label{fig:robolab_fruit_placement}
\end{figure}

\begin{figure}[H]
\centering
\includegraphics[width=0.82\linewidth]{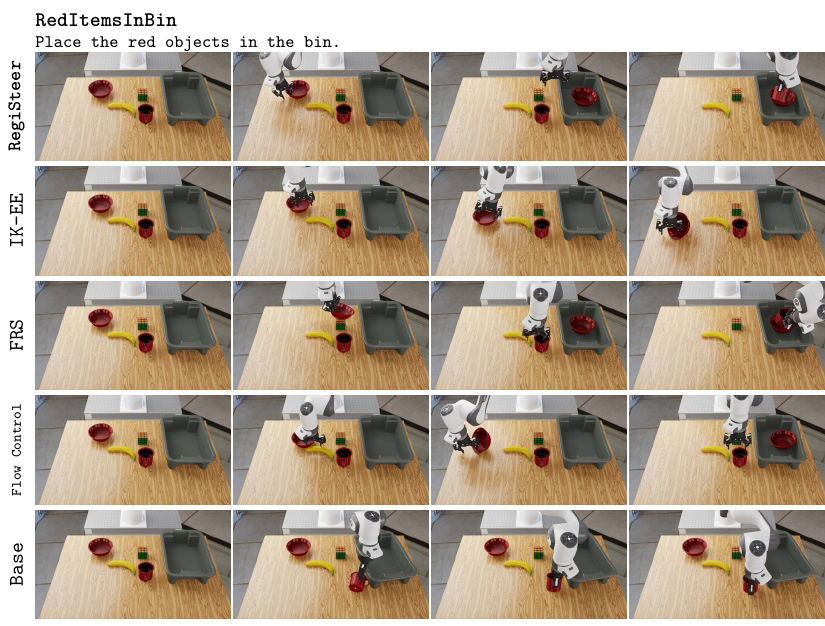}
\caption{\textbf{\myttt{RegiSteer} and \myttt{FRS} transfer both red objects to the bin.} \myttt{IK-EE} leaves the bowl outside the bin; \myttt{Flow Control} and the base policy do not complete both placements.}
\label{fig:robolab_color_selection}
\end{figure}

\begin{figure}[H]
\centering
\includegraphics[width=0.80\linewidth]{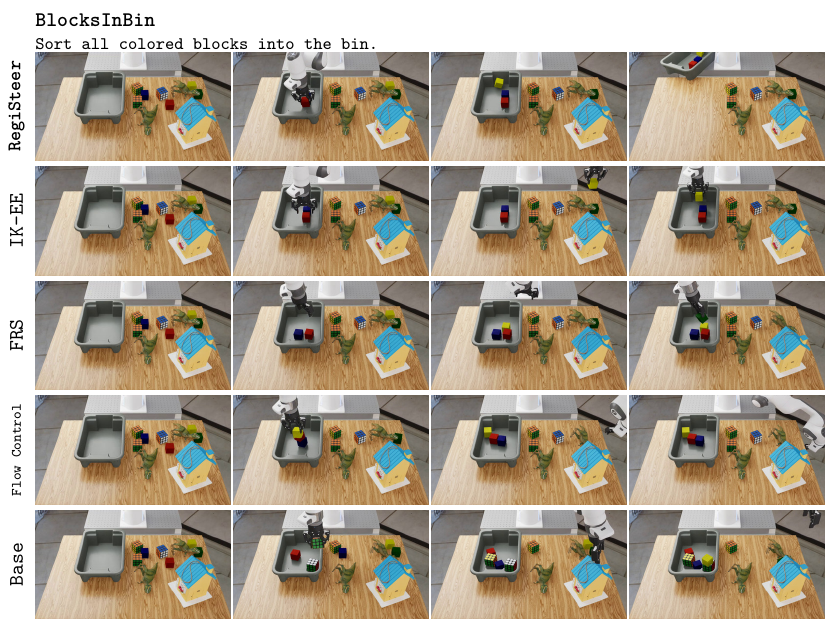}
\caption{\textbf{\myttt{RegiSteer} leaves the green block unsorted and lifts the bin.} \myttt{FRS} completes sorting; \myttt{IK-EE} holds the yellow block, \myttt{Flow Control} leaves the green block out, and the base policy also collects distractors.}
\label{fig:robolab_block_sorting_failure}
\end{figure}

\begin{figure}[H]
\centering
\includegraphics[width=0.80\linewidth]{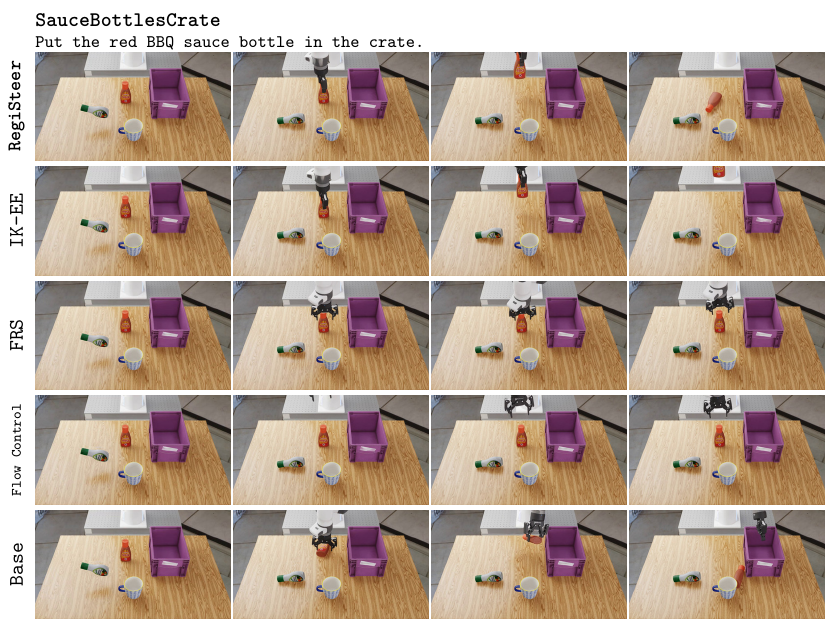}
\caption{\textbf{\myttt{RegiSteer} lifts the bottle but leaves it outside the crate.} \myttt{IK-EE} holds it aloft; \myttt{FRS} stalls near it, \myttt{Flow Control} hovers above it, and the base policy drops it beside the crate.}
\label{fig:robolab_sauce_bottle_failure}
\end{figure}

\Crefrange{fig:robolab_stacking}{fig:robolab_sauce_bottle_failure} compare \myttt{RegiSteer}, \myttt{IK-EE}, \myttt{FRS}, \myttt{Flow Control}, and the base $\pi_{0.5}$ policy on six tasks, followed by two \myttt{RegiSteer} failure cases. Each rollout shows four independently selected, chronological front-view frames.

\clearpage

\clearpage

\clearpage
\paragraph{Failure cases.}
Figures~\ref{fig:robolab_block_sorting_failure} and~\ref{fig:robolab_sauce_bottle_failure} show unsuccessful \myttt{RegiSteer} rollouts: partial sorting followed by lifting the bin, and repeated bottle grasps without placement.

\clearpage
\subsection{Additional LIBERO qualitative results}
\label{sec:libero_qualitative}

\begin{figure}[H]
\centering
\includegraphics[width=0.70\linewidth]{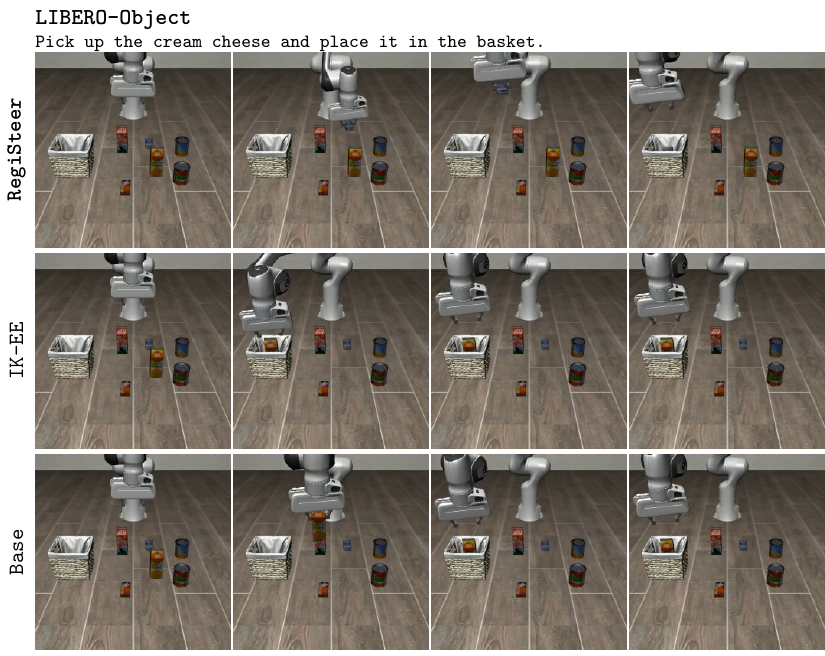}
\caption{\textbf{\myttt{RegiSteer} reaches the relocated cream cheese.} \myttt{IK-EE} and the base policy instead pick a different object and place it in the basket.}
\label{fig:libero_additional_rollouts}
\end{figure}

\begin{figure}[H]
\centering
\includegraphics[width=0.70\linewidth]{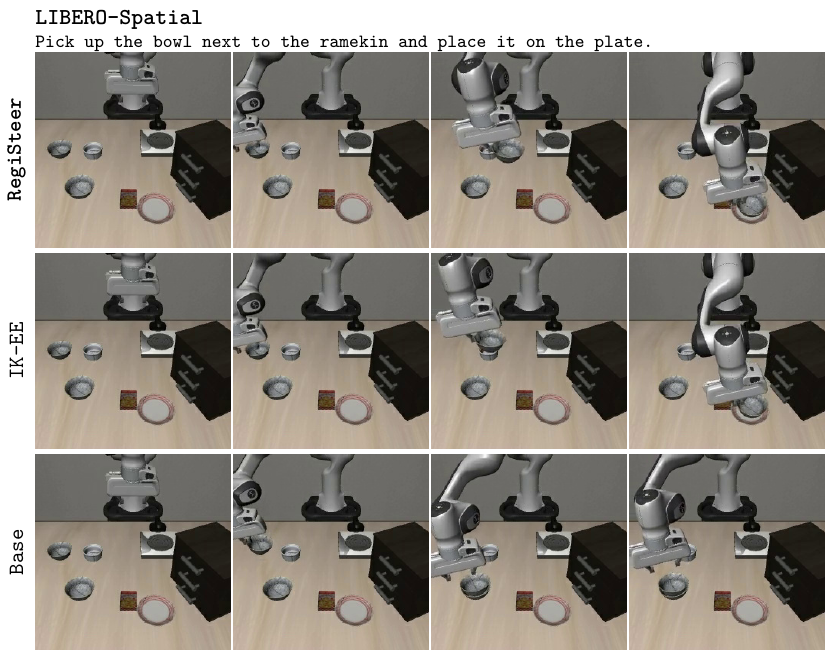}
\caption{\textbf{\myttt{RegiSteer} and \myttt{IK-EE} select the requested bowl.} They move the bowl beside the ramekin to the plate; the base policy moves a different bowl.}
\label{fig:libero_spatial_rollouts}
\end{figure}

\begin{figure}[H]
\centering
\includegraphics[width=0.70\linewidth]{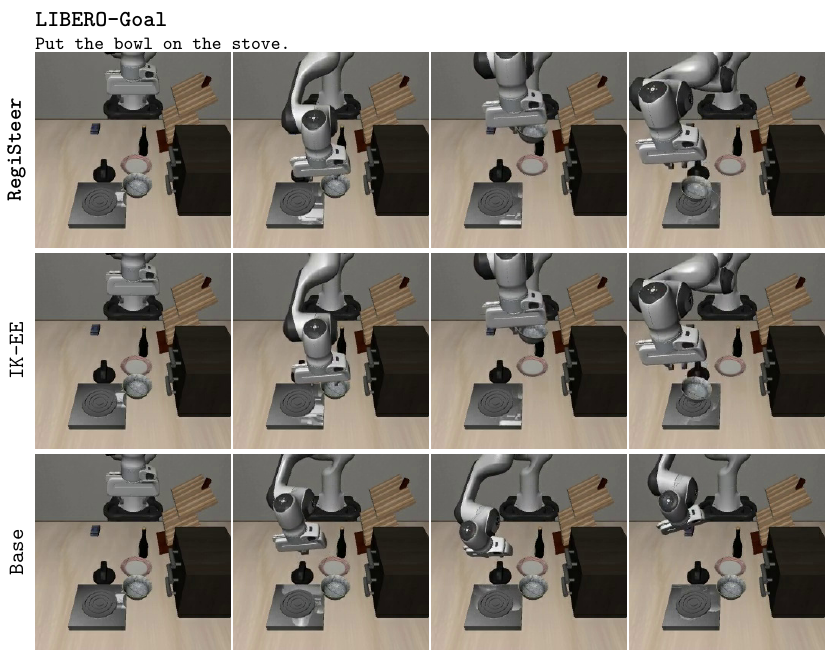}
\caption{\textbf{\myttt{RegiSteer} and \myttt{IK-EE} reach the relocated stove.} Both place the bowl on the stove, while the base policy leaves it off the stove.}
\label{fig:libero_goal_rollouts}
\end{figure}

\begin{figure}[H]
\centering
\includegraphics[width=0.70\linewidth]{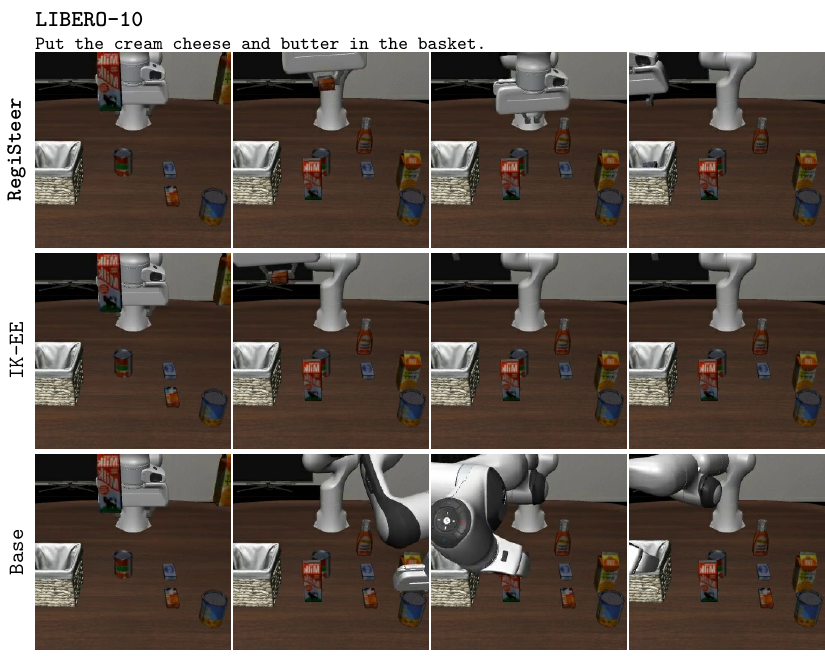}
\caption{\textbf{\myttt{RegiSteer} completes both placements in the basket.} \myttt{IK-EE} stops after the first object, while the base policy reaches toward the wrong locations.}
\label{fig:libero_long_horizon_rollouts}
\end{figure}

\Crefrange{fig:libero_additional_rollouts}{fig:libero_long_horizon_rollouts} compare \myttt{RegiSteer}, {IK-EE}, and the base OpenVLA policy on one task from each LIBERO suite under LIBERO-PRO \myttt{swap}. Each row shows four chronological agent-view frames from the same relocated-object layout, selected independently per rollout. {FRS} and {Flow Control} require diffusion/flow action heads and do not apply to OpenVLA's autoregressive decoder.

\clearpage

\FloatBarrier

\clearpage
\subsection{Direct visual control with Astra}
\label{sec:astra_comparison}

We expand the comparison in~\cref{fig:robolab_astra} between $\pi_{0.5}$+\myttt{RegiSteer} and GPT-6-Astra with high reasoning~\citep{openai2026gpt6astra}. Astra serves as an end-to-end robot controller, directly predicting motions from visual observations, whereas \myttt{RegiSteer} steers a pretrained VLA while retaining its learned manipulation behavior.

\paragraph{Experimental procedure.}
For the seven tasks below, Astra receives the task instruction, wrist and shoulder RGB images, and command history, and outputs a short visual rationale followed by seven joint targets and binary gripper commands. A simulator bridge interpolates these targets at 15 control steps per second and returns new observations after each action sequence. Astra receives no scene geometry and uses no VLA, inverse-kinematics solver, or external perception or planning module. We retain the DROID embodiment and native RoboLab task budgets. The simulation clock is paused during inference, so reasoning time does not consume the control budget.

\begin{figure}[H]
\centering
\includegraphics[width=0.88\linewidth]{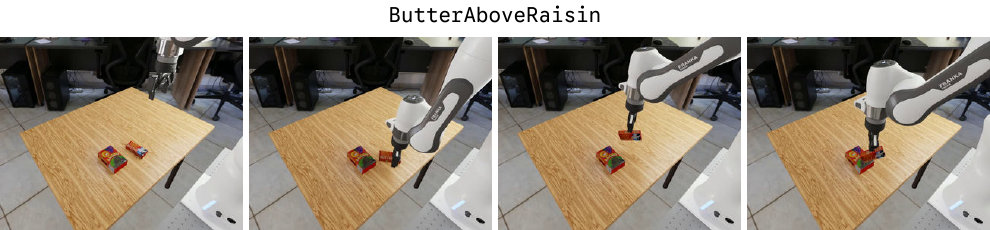}
\caption{\textbf{Astra does not let go of the butter.} It lifts the butter and lowers it above the raisin box. Native success terminates the episode with the gripper closed, so these frames do not demonstrate a released, stable stack.}
\label{fig:astra_butter}
\smallskip
\begin{minipage}{\linewidth}\footnotesize
\textit{Frame 1.} ``Move open fingers toward butter from the initial elevated pose''\par
\textit{Frame 2.} ``Butter lies between the fingers; close then lift to verify the grasp''\par
\textit{Frame 3.} ``Carry the grasped butter laterally over the raisin box''\par
\textit{Frame 4.} ``Center butter over raisin and lower it toward the top surface''
\end{minipage}
\end{figure}

\paragraph{Quantitative results.}
\Cref{tab:astra_objects} reports object counts from six \myttt{RegiSteer} \rev{trials} and three \rev{trials for the base $\pi_{0.5}$ and both Astra variants} per task. OBJ denotes the number of credited target placements divided by the total number of target opportunities, while SR denotes the fraction of trials in which all targets are credited. Overall OBJ pools object counts across tasks rather than averaging per-task percentages. Counts follow the task scoring protocol and do not necessarily indicate that every object was released and fully settled, as illustrated in~\cref{fig:astra_butter}.

\begin{table}[H]
\centering
\caption{\textbf{\rev{With the same geometry, Astra becomes comparable to \myttt{RegiSteer}.}} Entries show the object count for each trial, with Targets denoting the required number per trial. \rev{Astra + geometry receives at least the same geometric inputs as \myttt{RegiSteer}.} OBJ and SR are percentages \rev{pooled across tasks}.}
\label{tab:astra_objects}
\begingroup
\footnotesize
\setlength{\tabcolsep}{4pt}
\renewcommand{\arraystretch}{1.15}
\begin{tabular}{@{}rccccc@{}}
\toprule
Task & Targets & \rev{$\pi_{0.5}$} & Astra & \rev{Astra + geometry} & \myttt{RegiSteer} \\
\midrule
\myttt{ClutterPlastic} & 3 & \rev{2,2,2} & 2,2,3 & \rev{3,3,2} & 2,3,2,3,2,3 \\
\myttt{RedItemsInBin} & 2 & \rev{0,0,2} & 1,2,2 & \rev{1,2,2} & 2,1,1,2,2,0 \\
\myttt{CondimentsInBin} & 4 & \rev{0,1,1} & 3,1,1 & \rev{4,3,1} & 4,3,2,3,2,2 \\
\myttt{ToolOrganizationBoth} & 2 & \rev{1,0,0} & 0,0,0 & \rev{0,0,0} & 1,2,0,1,0,1 \\
\myttt{CannedFoodInBin} & 1 & \rev{0,1,0} & 1,1,0 & \rev{1,1,0} & 1,1,1,1,1,1 \\
\myttt{ButterAboveRaisin} & 1 & \rev{0,0,0} & 1,1,1 & \rev{1,1,1} & 1,1,1,1,1,1 \\
\myttt{LargerObjectRaisinBoxInBin} & 1 & \rev{0,0,0} & 0,0,0 & \rev{1,1,0} & 1,1,1,1,0,1 \\
\midrule
\rev{OBJ (\%)} &  & \rev{28.6} & 52.4 & \rev{66.7} & \cellcolor{cyan!15}\textbf{72.6} \\
\rev{SR (\%)} &  & \rev{9.5} & 38.1 & \rev{57.1} & \cellcolor{cyan!15}\textbf{59.5} \\
\bottomrule
\end{tabular}
\endgroup
\end{table}

\myttt{RegiSteer} receives credit for 61 of 84 target opportunities, compared with 22 of 42 for Astra, and completes 25 of 42 trials, compared with 8 of 21. This corresponds to overall gains of 20.2 percentage points in OBJ and 21.4 points in SR. The largest task-level differences occur in tool organization and larger-box placement. Astra performs better on red-item sorting, while both methods receive full credit on butter placement. Thus, \myttt{RegiSteer}'s overall advantage is consistent across the aggregate metrics but does not extend to every individual task.

\rev{\paragraph{Astra with the same geometric inputs.}
We also re-ran Astra with at least the same information as \myttt{RegiSteer}. At each decision step, it receives the RGB images, a JSON file with the simulator object poses, two-view estimates from the instance masks, and the robot state, and it can query the exact object and gripper geometry. \myttt{RegiSteer} only uses coarse boxes estimated from 2D masks (\cref{sec:waypoint_assignment}). With this geometry, Astra improves to $66.7\%$ OBJ / $57.1\%$ SR (\cref{tab:astra_objects}), mainly in \myttt{CondimentsInBin} and \myttt{LargerObjectRaisinBoxInBin}, and becomes comparable to \myttt{RegiSteer}, whose remaining lead comes from \myttt{ToolOrganizationBoth}. The geometry does not help in tool organization, because both Astra and $\pi_{0.5}$ have difficulty grasping the hammers by their affordances. The simulation clock pauses during inference for both methods, but Astra needs 38\,s per decision, while \myttt{RegiSteer} needs 177\,ms per query (\cref{tab:registeer_runtime})}.

\begin{figure}[H]
\centering
\includegraphics[width=0.88\linewidth]{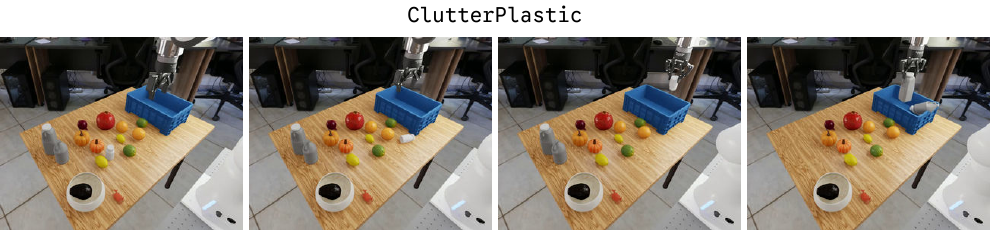}
\caption{\textbf{Astra recovers a missed placement and transfers all three bottles.} The small bottle first lands outside the bin, then is recovered. The episode ends with the final jug released over the bin, before its settling is observed.}
\label{fig:astra_clutter}
\smallskip
\begin{minipage}{\linewidth}\footnotesize
\textit{Frame 1.} ``Move open hand toward central plastic bottle while staying above clutter''\par
\textit{Frame 2.} ``Bottle settled on tabletop outside bin; approach for recovery''\par
\textit{Frame 3.} ``Release recovered bottle over bin interior''\par
\textit{Frame 4.} ``Release final milk jug into bin and allow settling''
\end{minipage}
\end{figure}

\begin{figure}[H]
\centering
\includegraphics[width=0.88\linewidth]{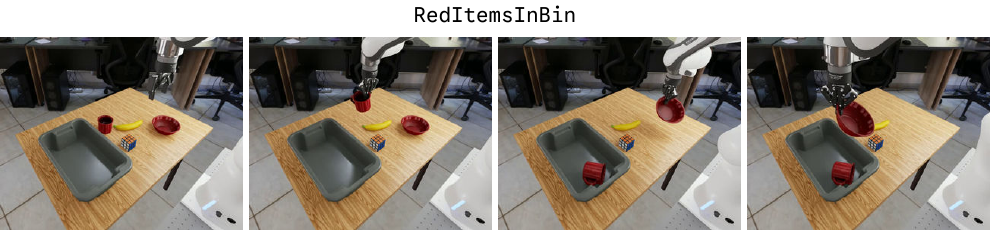}
\caption{\textbf{Astra transfers the red cup and bowl to the bin.} After an initial missed cup grasp, it lifts the cup by its rim, then grasps and transfers the bowl. The task receives credit for both objects.}
\label{fig:astra_red_items}
\smallskip
\begin{minipage}{\linewidth}\footnotesize
\textit{Frame 1.} ``The open gripper is elevated above the red bowl region. Lower and extend slightly while maintaining a downward wrist.''\par
\textit{Frame 2.} ``Both cameras show the cup lifted with the gripper. Swing toward the grey bin while holding the rim.''\par
\textit{Frame 3.} ``Bowl is visibly lifted by its rim. Raise slightly and transfer it over the bin while retaining the grasp.''\par
\textit{Frame 4.} ``Bowl hangs near the bin edge. Move farther over its interior, lower gently, release, and retreat.''
\end{minipage}
\end{figure}

\begin{figure}[H]
\centering
\includegraphics[width=0.88\linewidth]{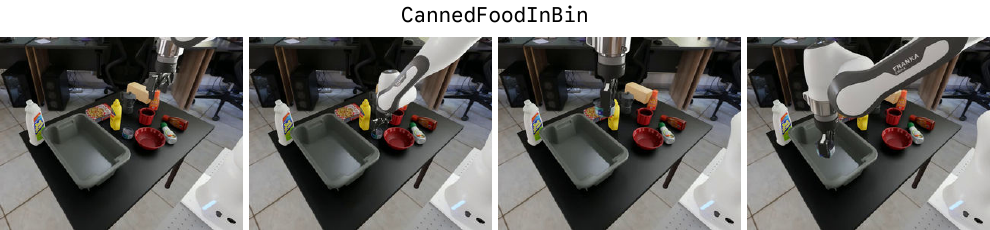}
\caption{\textbf{Astra grasps the can and carries it into the bin.} Visual feedback guides alignment, lifting, and transfer. Native success occurs during the release command.}
\label{fig:astra_can}
\smallskip
\begin{minipage}{\linewidth}\footnotesize
\textit{Frame 1.} ``The small round metal can lies between mustard and bowl near bin. Lower the open gripper toward that can while shifting modestly across the table.''\par
\textit{Frame 2.} ``Can is centered between jaws. Lower slightly to its sidewall, close, then lift for visual confirmation.''\par
\textit{Frame 3.} ``Held can is above the bin opening but near an edge in wrist view. Move farther over the interior and lower before releasing.''\par
\textit{Frame 4.} ``Can is above the bin floor with clearance from walls in shoulder view. Open jaws and withdraw to detach.''
\end{minipage}
\end{figure}

\begin{figure}[H]
\centering
\includegraphics[width=0.88\linewidth]{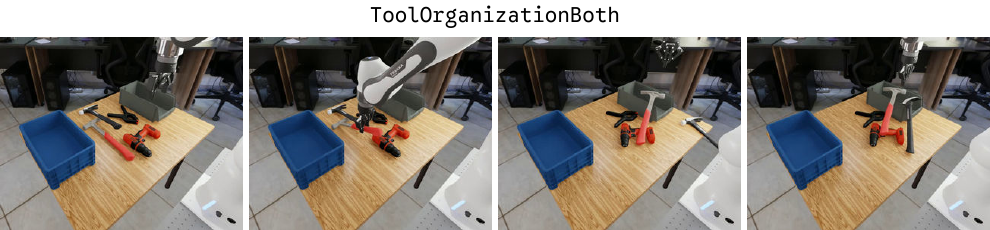}
\caption{\textbf{Repeated slips prevent Astra from placing either hammer.} The red hammer slips during transfer, followed by the black hammer. Both finish leaning outside the right bin, and other tools are displaced during recovery attempts.}
\label{fig:astra_tools}
\smallskip
\begin{minipage}{\linewidth}\footnotesize
\textit{Frame 1.} ``Move the open gripper out above the hammer handles, keeping clear of the drill and pliers.''\par
\textit{Frame 2.} ``The red hammer is visibly held; lift clear, then move above the gray bin on the right.''\par
\textit{Frame 3.} ``The black hammer slipped onto the right tabletop edge, with its head still supported. Approach the upright red handle for recovery while monitoring the black hammer.''\par
\textit{Frame 4.} ``The black hammer slipped safely back onto the tabletop against the bin. Use the remaining time for a short handle regrasp and inward lift.''
\end{minipage}
\end{figure}

\begin{figure}[H]
\centering
\includegraphics[width=0.88\linewidth]{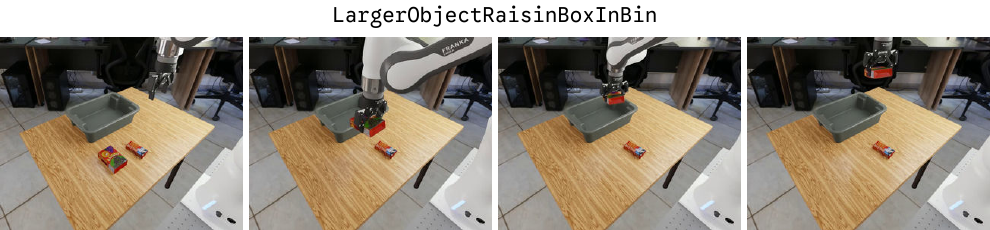}
\caption{\textbf{Astra lifts the larger raisin box but does not complete placement.} After several grasp attempts, it carries the box over the bin. The box remains caught in the gripper, and the episode times out without placement credit.}
\label{fig:astra_raisin_box}
\smallskip
\begin{minipage}{\linewidth}\footnotesize
\textit{Frame 1.} ``Fresh scene shows larger raisin box in foreground beside butter. Approach foreground with a folded elbow, maintaining clearance from the bin.''\par
\textit{Frame 2.} ``The raisin is visibly lifted in the closed fingers. Extend the arm toward the grey bin while maintaining height and closure.''\par
\textit{Frame 3.} ``Both views show the held raisin above the grey bin interior. Open the gripper to place it, then withdraw slightly while allowing it to settle.''\par
\textit{Frame 4.} ``The box remains wedged between open-command fingers after release. Lower it into the bin and vary wrist alignment slightly to let the receptacle support it and free the jaws within remaining budget.''
\end{minipage}
\end{figure}

\clearpage
\paragraph{Qualitative rollouts and visual rationales.}
\Crefrange{fig:astra_clutter}{fig:astra_butter} show Astra rollouts with four chronological shoulder-view frames each, cropped consistently to the workspace. The complete saved rationale for each selected observation appears below its caption. Rationales describe Astra's observation or intended next action, rather than verified outcomes. Frames precede the corresponding actions; captions summarize the full rollout outcomes.

\clearpage
\paragraph{Failure cases.}
\Crefrange{fig:astra_tools}{fig:astra_butter} show Astra's placement failures: dropped hammers, a raisin box caught in the gripper, and butter held above the target without release. The butter rollout receives native success credit despite the incomplete placement.

\FloatBarrier

\clearpage
\begin{revision}
\subsection{Additional baselines and steering objectives}
\label{sec:additional_baselines}

\subsubsection{Decomposed prompts}
\label{sec:decomposed_prompts}

We give $\pi_{0.5}$ one instruction per object on the seven tasks of~\cref{fig:robolab_astra} (\cref{tab:decomposed_prompts}) and move to the next object once the simulator detects that the current one is placed. Decomposition adds only 2.4 OBJ points, against 44.0 for \myttt{RegiSteer} (\cref{tab:decomposed_main}). The compound $\pi_{0.5}$ result uses three trials per task, as in~\cref{tab:astra_objects}, and the other entries six. In our rollouts, $\pi_{0.5}$ with per-object prompts still often heads for the wrong object on crowded tables (\myttt{CondimentsInBin}). This agrees with~\citet{chen2026steerable}, who find that subtasks alone are not a viable interface for directing a low-level VLA.

\begin{table}[H]
\revisioncolor
\centering
\caption{\rev{\textbf{Compound and decomposed instructions.} The decomposed prompt lists one instruction per target object.}}
\label{tab:decomposed_prompts}
\footnotesize
\setlength{\tabcolsep}{4pt}
\begin{tabular}{@{}>{\raggedleft\arraybackslash}p{0.32\linewidth}p{0.27\linewidth}p{0.37\linewidth}@{}}
\toprule
Task & Compound instruction & Decomposed (one per object) \\
\midrule
\myttt{ClutterPlastic} & Put all plastic bottles away in the bin & pick up white packer bottle / milk jug / jug a and put in the right bin \\
\myttt{RedItemsInBin} & Put all the red things in the grey bin & pick up mug / bowl and put in the grey bin \\
\myttt{CondimentsInBin} & Sort the sauce condiments into the grey bin & pick up mustard / ranch dressing / bbq sauce bottle / bbq sauce bottle and put in the grey bin \\
\myttt{ToolOrganizationBoth} & Put hammers in the right bin & pick up red hammer / husky hammer and put in the right bin \\
\myttt{CannedFoodInBin} & Put the canned food in the grey bin & same (single object) \\
\myttt{ButterAboveRaisin} & Pick up the butter box and place it on top of the raisin box & same (single object) \\
\myttt{LargerObjectRaisinBoxInBin} & Place the larger object in the grey bin & same (single object) \\
\bottomrule
\end{tabular}
\end{table}

\subsubsection{Other steering objectives}
\label{sec:steering_objectives}

\textbf{Register steering also works for objectives beyond direction, and these objectives can be combined.} Besides direction, register steering also controls speed, the gripper, and the wrist orientation in closed loop (\cref{tab:steering_objectives}). Only slowing down needs a target-valued loss with several updates, because a single fixed-size step overshoots.

\begin{table}[H]
\revisioncolor
\centering
\caption{\rev{\textbf{Other steering objectives.} Closed-loop steering of $\pi_{0.5}$ with 18 samples per objective. \emph{Effect}: average change caused by steering. Measured in closed loop, so values are not directly comparable with the single-chunk columns of~\cref{tab:channels}.}}
\label{tab:steering_objectives}
\footnotesize
\begin{tabular}{@{}rl@{}}
\toprule
Objective & Effect \\
\midrule
Direction (our loss) & gain 1.68, alignment 0.64 \\
Faster motion & chunk travels $3.6\times$ farther in the same direction \\
Gripper closing & $87\%$ of open gripper commands become closed \\
Wrist rotation & wrist turns by $1.7$--$7.3^\circ$ \\
Approach-axis tilt & approach axis tilts by $1.1$--$4.7^\circ$ \\
\bottomrule
\end{tabular}
\end{table}

Objectives can also be combined. We test this on $\pi_{0.5}$ with the direction and gripper objectives of~\cref{tab:steering_objectives}, and with two direction objectives, $+x$ and $+y$. The gripper gradient is $86\times$ larger than the direction gradient, so we normalize each gradient before combining them. The normalized gradients point in clearly different directions (condition number $\leq 13.7$). We report each combined effect relative to the same objective steered alone, and alignment as in~\cref{tab:channels}.
\begin{itemize}
    \setlength{\itemsep}{1pt}\setlength{\parskip}{0pt}\setlength{\topsep}{2pt}
    \item \textbf{One residual for two objectives.} We compute one residual from both the direction and the gripper objective. It keeps $89\%$ of the direction effect and $87\%$ of the gripper effect that each objective reaches alone, so one residual can carry two objectives.
    \item \textbf{Adding pre-computed residuals.} We compute the direction and gripper residuals separately and add them, which keeps $94\%$ and $87\%$ of the two effects. Likewise, adding the residuals computed for $+x$ and $+y$ moves the end effector along the diagonal with alignment $0.64$--$0.84$ ($0.60$--$0.79$ after rescaling the sum to unit norm), at least as well as a residual computed directly for the diagonal ($0.57$--$0.65$). Residuals can therefore be pre-computed per objective and combined by addition.
    \item \textbf{Reusing a residual at a new arm pose.} We compute a direction residual at one arm pose and apply it at another. Its alignment drops to $0.46$, against $0.68$ when the residual is recomputed at the new pose. The simulation study therefore recomputes the residual at every query.
\end{itemize}

\FloatBarrier

\subsection{Statistical tests}
\label{sec:statistical_tests}

\Cref{tab:statistical_tests} lists the significance tests at a level of $0.05$. All tested comparisons on the 120 RoboLab tasks, with noisy or perceived waypoints, and with the simulator clock running at $\sigma=8$\,cm are significant. With exact waypoints ($\sigma=0$), IK-EE leads \myttt{RegiSteer} on average over the three tasks of~\cref{tab:noise_robustness}, so we test only the noisy settings there. Two other comparisons are not significant. The placement difference in~\cref{tab:channels} ($2.46$ vs.\ $2.08$) is measured on a single task with 10 seeds and 5 rollouts each, because~\cref{tab:channels} is a small screen for choosing the baselines of the full evaluation. The same comparison over the 120 RoboLab tasks is significant for every policy, so we rely on that test. Against the base policy, OBJ improves, stays the same or gets worse in 58 / 45 / 17 of the 120 tasks for $\pi_{0.5}$, 61 / 54 / 5 for $\pi_0$, and 63 / 41 / 16 for GR00T N1.6, and most unchanged tasks are ones where neither method places an object. On LIBERO-PRO, \myttt{RegiSteer} leads IK-EE overall ($65.0\%$ vs.\ $60.0\%$) and in three of four suites, but the difference is not significant. These scenes are simple and uncluttered, which leaves little room between two methods that both reach the relocated objects.

\begin{table}[H]
\revisioncolor
\centering
\caption{\rev{\textbf{Significance tests.} All comparisons are between \myttt{RegiSteer} and the listed method. The last column marks significance at a level of $0.05$.}}
\label{tab:statistical_tests}
\footnotesize
\setlength{\tabcolsep}{4pt}
\resizebox{\linewidth}{!}{%
\begin{tabular}{@{}rlllcc@{}}
\toprule
Versus & Measure & Data & Test & $p$ & Significant \\
\midrule
IK-EE & OBJ\% & 9 policy--difficulty cells (\cref{tab:robolab_detailed}) & two-sided sign test & $0.004$ & yes \\
IK-EE & OBJ\%, $\pi_{0.5}$ & 120 tasks, six shared seeds each & Wilcoxon signed-rank & $0.018$ & yes \\
IK-EE & OBJ\%, $\pi_0$ & 120 tasks, six shared seeds each & Wilcoxon signed-rank & $<0.001$ & yes \\
IK-EE & OBJ\%, GR00T N1.6 & 120 tasks, six shared seeds each & Wilcoxon signed-rank & $<0.001$ & yes \\
IK-EE & Objects placed & 60 noisy episodes (\cref{tab:noise_robustness}) & paired permutation & $0.021$ & yes \\
IK-EE & Objects placed & six noisy settings (\cref{tab:noise_robustness}) & two-sided sign test & $0.031$ & yes \\
Planner & Objects placed & 60 noisy episodes (\cref{tab:planner}) & paired permutation & $0.02$ & yes \\
Planner & Objects placed & 42 trials, segmentation waypoints & paired permutation & $0.03$ & yes \\
IK-EE & Objects placed & 42 trials, segmentation waypoints & paired permutation & $0.004$ & yes \\
IK-EE & Objects placed & clock running, $\sigma=8$\,cm (\cref{tab:registeer_runtime}) & paired permutation & $0.02$ & yes \\
IK-EE & Task success & 20 real-robot trials (\cref{tab:ik-ee-robot}) & two-sided Fisher exact & $0.004$ & yes \\
IK-EE & Objects placed & 10 seeds $\times$ 5 rollouts (\cref{tab:channels}) & paired test & $0.19$ & no \\
IK-EE & SR\% & LIBERO-PRO overall (\cref{tab:openvla_libero_eval}) & $z$-test & $0.46$ & no \\
\bottomrule
\end{tabular}}
\end{table}

\FloatBarrier

\end{revision}

\clearpage
\subsection{\rev{Action register sites}}
\label{sec:register_sites}

\rev{\Cref{tab:register_sites} lists every site of $\mathcal{R}$ drawn in~\cref{fig:register_locations}, as (row, column) on each token grid, counted from 0 at the top-left patch. All main steering experiments use exactly these sites, and we will also release the index files with the code.}

\begin{table}[H]
\revisioncolor
\centering
\caption{\rev{\textbf{Coordinates of the action register sites $\mathcal{R}$ in~\cref{fig:register_locations}.} Each pair is (row, column) on the token grid of that policy and view, counted from 0 at the top-left patch.}}
\label{tab:register_sites}
\footnotesize
\setlength{\tabcolsep}{3pt}
\begin{tabular}{@{}llccp{0.62\linewidth}@{}}
\toprule
Policy & View & Grid & Sites & Coordinates (row, column) \\
\midrule
$\pi_{0.5}$ & Exterior & $16\times16$ & 21 & (0,0), (0,1), (0,9), (0,11), (0,14), (0,15), (1,0), (1,15), (2,15), (14,0), (14,1), (14,15), (15,1), (15,3), (15,4), (15,8), (15,9), (15,10), (15,12), (15,14), (15,15) \\
 & Wrist & $16\times16$ & 14 & (0,1), (0,9), (2,15), (13,15), (14,1), (15,3), (15,5), (15,8), (15,9), (15,11), (15,12), (15,13), (15,14), (15,15) \\
$\pi_0$ & Exterior & $16\times16$ & 16 & (0,15), (1,1), (1,4), (1,15), (2,15), (13,11), (13,15), (14,11), (14,15), (15,0), (15,1), (15,3), (15,11), (15,12), (15,14), (15,15) \\
 & Wrist & $16\times16$ & 16 & (0,0), (0,11), (1,15), (13,12), (13,13), (13,15), (14,3), (14,11), (14,12), (14,15), (15,0), (15,1), (15,3), (15,12), (15,14), (15,15) \\
GR00T N1.6 & Exterior & $9\times16$ & 12 & (0,0), (0,1), (0,2), (0,3), (0,4), (0,5), (0,6), (1,0), (1,1), (1,15), (2,0), (8,11) \\
 & Wrist & $9\times16$ & 8 & (0,0), (1,0), (1,15), (8,11), (8,12), (8,13), (8,14), (8,15) \\
OpenVLA & Single view & $16\times16$ & 12 & (0,0), (0,1), (0,6), (0,7), (0,13), (2,6), (4,6), (4,7), (4,8), (7,2), (7,6), (7,7) \\
MolmoAct2 & Single view & $27\times27$ & 2 & (18,0), (19,0) \\
\bottomrule
\end{tabular}
\end{table}

\subsection{AI disclosure information}
\label{sec:ai_disclosure}
We evaluated GPT-6-Astra, a generative AI model, as a robot-control comparison (\cref{sec:astra_comparison}). We also used generative AI tools to write code for automating ablation experiments. Additionally, we used these tools to refine the writing and layout of the submission. We have reviewed all AI-assisted work and double-checked the experimental results produced using the automation scripts. We take responsibility for the final content of this work, including text, claims, and artifacts produced with the aid of generative AI.

\end{document}